\pdfoutput=1

\documentclass{article}

\PassOptionsToPackage{round,authoryear}{natbib}
\PassOptionsToPackage{dvipsnames,table}{xcolor}
\usepackage{main}

\usepackage{times}

\usepackage[T1]{fontenc}

\usepackage[utf8]{inputenc}

\usepackage{tabularx}
\usepackage{booktabs}
\usepackage{multirow}

\usepackage{graphicx}
\usepackage{float}
\usepackage{amssymb}

\usepackage[hyphens]{url}
\definecolor{mydarkblue}{rgb}{0,0.08,0.45}
\usepackage[colorlinks=true,linkcolor=mydarkblue,citecolor=mydarkblue,filecolor=mydarkblue,urlcolor=mydarkblue]{hyperref}
\usepackage{fancyhdr}
\usepackage{xspace}

\usepackage{amsmath}

\usepackage{pifont}
\newcommand{\cmark}{\ding{51}}%
\usepackage{enumitem}

\usepackage{microtype}

\usepackage[normalem]{ulem}
\usepackage{makecell}
\usepackage[most]{tcolorbox}
\usepackage{array}
\usepackage{needspace}

\setlist[itemize,1]{leftmargin=10pt}
\makeatletter
\renewcommand{\paragraph}{\@startsection{paragraph}{4}{\z@}{.5em}{-.4em}{\bfseries}}
\makeatother

\definecolor{cClosed}{RGB}{235,242,250}
\definecolor{cOpen}{RGB}{239,246,238}
\definecolor{cOurs}{RGB}{248,242,231}
\definecolor{cFull}{RGB}{255,223,186}

\definecolor{zjucolor}{RGB}{0,102,204}
\definecolor{tongjicolor}{RGB}{34,139,34}
\definecolor{yalecolor}{RGB}{0,53,107}

\DeclareRobustCommand{\zju}{\ensuremath{\hspace{.1em}^{\textcolor{zjucolor}{\boldsymbol{Z}}}}}
\DeclareRobustCommand{\tongji}{\ensuremath{\hspace{.1em}^{\textcolor{tongjicolor}{\boldsymbol{T}}}}}
\DeclareRobustCommand{\yale}{\ensuremath{\hspace{.1em}^{\textcolor{yalecolor}{\boldsymbol{Y}}}}}

\newcommand{\ours}{\textsc{Ab}Forge\xspace}
\newcommand{\oursmodel}{\textsc{Ab}Forge-8B\xspace}
\newcommand{\sftdata}{\textsc{Ab}Forge-SFT-50K\xspace}
\newcommand{\rldata}{\textsc{Ab}Forge-RL-30K\xspace}
\newcommand{\benchmark}{Ablation-Eval\xspace}
\newcommand{\eg}{\hbox{\emph{e.g.,}}\xspace}
\newcommand{\ie}{\hbox{\emph{i.e.,}}\xspace}

\newcommand{\huggingface}{\raisebox{-1.5pt}{\includegraphics[height=1.05em]{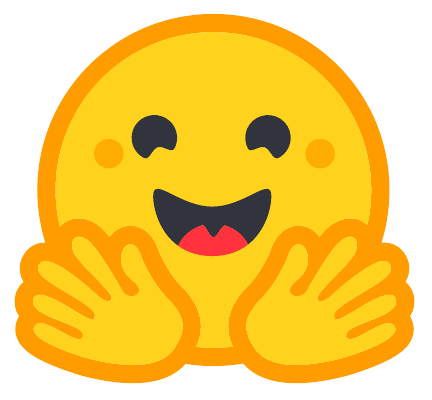}}\xspace}
\newcommand{\github}{\raisebox{-1.5pt}{\includegraphics[height=1.05em]{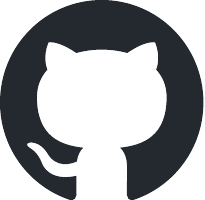}}\xspace}

\title{\fontsize{15}{17}\selectfont \ours: Advancing Experimental Reasoning in LLMs from\\Verification Targets to Controlled Ablation Design}

\author{
\textbf{Cai Xu}\zju \qquad
\textbf{Zheyuan Yang}\tongji \qquad
\textbf{Yilun Zhao}\yale$^{\dagger}$ \\ [7pt]
{\small \zju~Zhejiang University \hspace{1.5em}
\tongji~Tongji University \hspace{1.5em}
\yale~Yale University}
}

\begin{document}

\fancyhf{}
\renewcommand{\headrulewidth}{0pt}
\renewcommand{\footrulewidth}{0pt}
\setlength{\headheight}{27pt}
\addtolength{\topmargin}{-7pt}
\setlength{\headsep}{3pt}
\lhead{%
    \includegraphics[height=0.8cm]{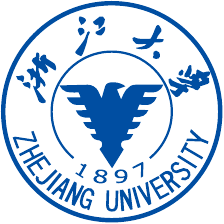}\hspace{0.3cm}%
    \includegraphics[height=0.8cm]{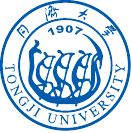}\hspace{0.3cm}%
    \raisebox{0.15cm}{\includegraphics[height=0.5cm]{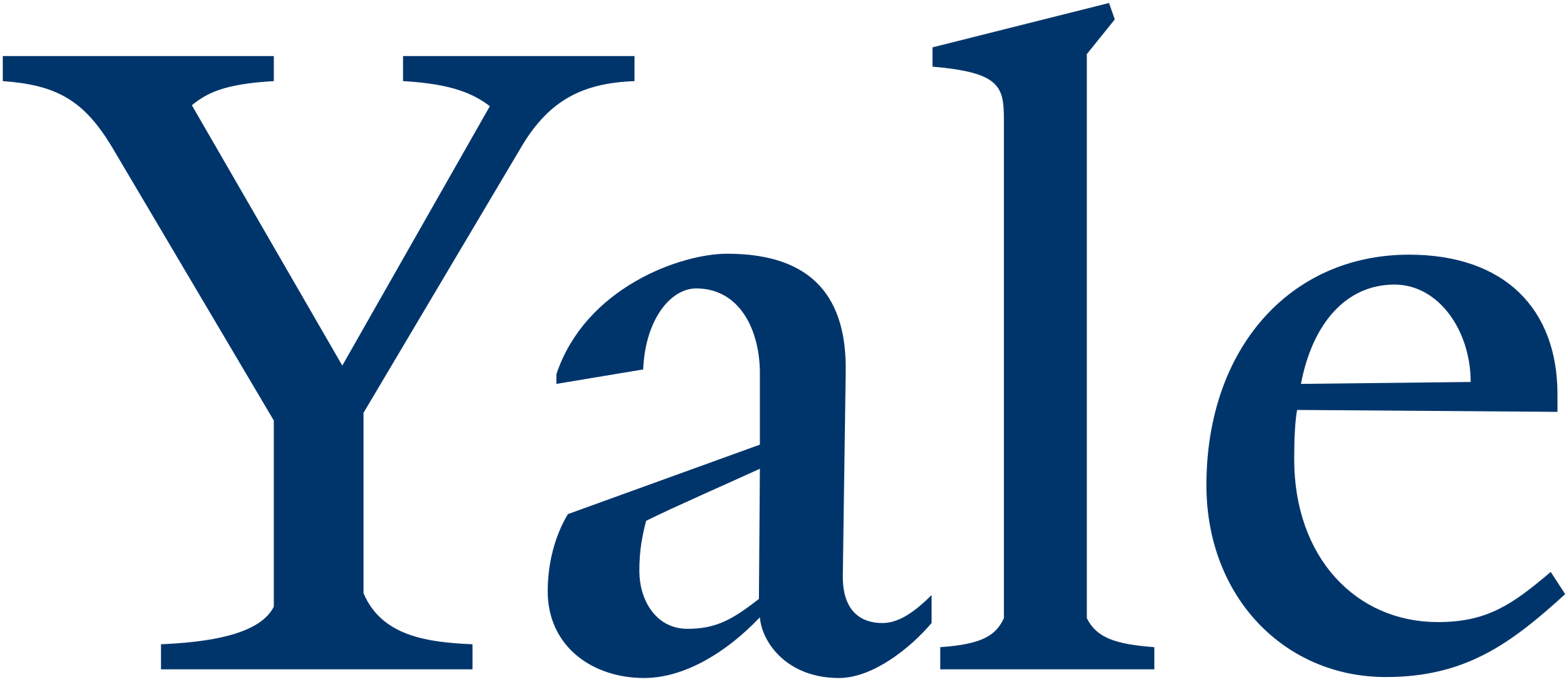}}%
}
\makeatletter
\renewcommand{\@toptitlebar}{%
  \vskip -0.35cm
  {\color{black}\hrule height 1\p@}
  \vskip 0.20in
  \vskip -\parskip%
}
\makeatother

\maketitle
{\renewcommand{\thefootnote}{$\dagger$}\footnotetext{Corresponding author: \href{mailto:yilun.zhao@yale.edu}{yilun.zhao@yale.edu}.}}
\thispagestyle{fancy}
\pagestyle{plain}

\begin{center}\vspace{-2.2em}
{\small \href{https://huggingface.co/collections/SlowGuess/abforge}{\huggingface\,Data \& Models} \qquad
\href{https://github.com/SlowGuess/Abforge}{\github\,Code}}
\end{center}
\vspace{1.4em}

\begin{abstract}
Ablation studies test which components of a method are responsible for its results. Designing one requires two decisions: what to test, and how to test it with a controlled comparison that changes only the target factor. We formulate these decisions as two tasks, \emph{Ablation Objective Identification} and \emph{Ablation Experiment Synthesis}, and present \ours, a post-training framework for both. \ours reconstructs complete ablation specifications from papers, recovering the baselines and protocols that ablation sections leave out, and synthesizes reasoning traces with an audit loop: a generator that sees only the task input drafts an answer, and an auditor that sees the full paper critiques it. We train Qwen-3-8B on these traces with SFT and then GRPO with task-specific rewards, yielding \oursmodel. To evaluate both tasks, we introduce \benchmark, a benchmark of 1,000 expert-annotated instances with target-specific rubrics. On a 200-instance evaluation subset, \oursmodel improves objective identification from 45.8 to 59.2 and experiment synthesis from 51.8 to 67.8, outperforming all evaluated open-source models released before it, including much larger ones. It also improves over the base model on the external AbGen and AblationBench benchmarks. Removing the audit loop lowers experiment synthesis by 10.3 points. These results point to paper-grounded post-training as a path toward LLMs that design reliable experiments.

\end{abstract}

\vspace{1.0em}
\begin{figure}[H]
    \centering
    \includegraphics[width=0.485\linewidth,trim=0 183.8 0 0,clip]{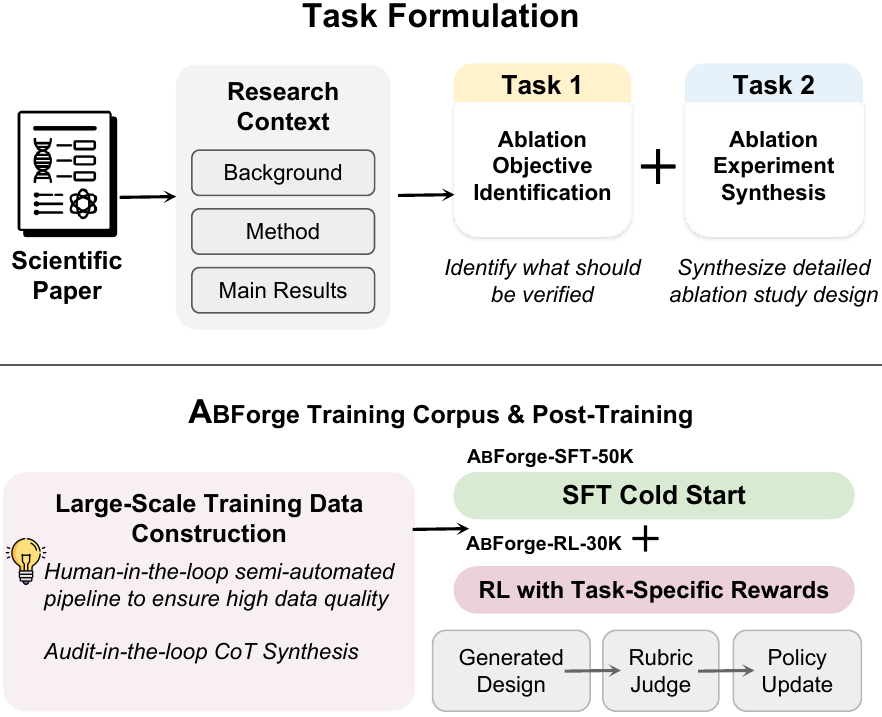}\hfill
    \textcolor{black!60}{\rule{0.4pt}{0.183\linewidth}}\hfill
    \includegraphics[width=0.485\linewidth,trim=0 -6.2 0 190,clip]{images/figure1.pdf}
    \caption{Overview of \ours. \textbf{Left:} Given a paper's ablation-free research context, Task~1 identifies what to verify, and Task~2 designs a controlled experiment for a given objective. \textbf{Right:} We build \sftdata and \rldata with a human-in-the-loop pipeline and audit-in-the-loop chain-of-thought (CoT) synthesis, then train Qwen-3-8B into \oursmodel with SFT followed by RL with task-specific rewards.}
    \label{fig:overview}
\end{figure}

\section{Introduction}

Ablation studies are a cornerstone of scientific practice. They provide a principled way to isolate the effects of individual design choices, support causal claims about system performance, and distinguish essential components from incidental ones~\cite{elangovan-etal-2024-principles, zhao-etal-2025-abgen}. Yet designing a rigorous ablation study remains both labor-intensive and intellectually demanding. Meaningful ablations require researchers not only to alter system components, but also to reason carefully about hypotheses, variable isolation, fairness of comparison, evaluation criteria, and the interpretation of outcomes~\cite{dodge-etal-2019-show}. As LLM-based research agents begin to plan and run experiments end to end~\citep{yamada2025aiscientistv2workshoplevelautomated, weng2025cycleresearcher}, whether they can design such controlled comparisons becomes a practical question.

Designing an ablation study involves two distinct decisions. A researcher must first judge which component, design choice, or assumption most needs verification, reasoning globally about the paper's claims and their empirical support; they must then instantiate that objective as a controlled experiment that changes the target factor while keeping the remaining setup fixed. We formulate these decisions as \emph{Ablation Objective Identification} (Task~1) and \emph{Ablation Experiment Synthesis} (Task~2; \autoref{fig:overview}). Task~1 identifies paper-specific ablation objectives, \ie the verification targets that ablations should test, and Task~2 specifies the baseline, variants, and controls for a given objective. We use the ablations reported in each source paper as references, so the model receives a research context from which all ablation content has been removed. We evaluate the two tasks separately and train one model on both.

Training data for these tasks cannot be obtained by copying ablation paragraphs from papers, for two reasons. First, ablation sections are incomplete: they state what was changed and what happened, while the baseline configuration, training protocol, datasets, and metrics are described elsewhere in the paper. We therefore present \textbf{\ours}, a post-training framework that splits each paper into individual ablation studies and recovers the missing details of each from the full text (\autoref{fig:train_data_pipeline}). Second, papers rarely explain how their authors arrived at an ablation, so the reasoning has to be synthesized. \ours uses audit-in-the-loop synthesis (\autoref{fig:sft_data_synthesis_framework}): a generator drafts a reasoning trace from the task input alone, an auditor that sees the full paper and the reference annotation points out unsupported assumptions and missing controls, and the generator revises the draft using this feedback and the reference annotation. Applied to 80,327 papers, this pipeline yields traces for supervised fine-tuning (SFT) and data for reinforcement learning (RL) on both tasks. We fine-tune Qwen-3-8B on the traces and then optimize it with Group Relative Policy Optimization (GRPO), rewarding objective matching and specificity for Task~1 and target-specific reward rubrics for Task~2; we call the resulting model \oursmodel.

Existing benchmarks each cover one of these decisions. AbGen~\citep{zhao-etal-2025-abgen} evaluates the design of an ablation once its objective is given, and AblationBench~\citep{abramovich2025ablationbench} evaluates whether agents can propose the ablations a paper's authors ran; neither provides training data. We introduce \textbf{\benchmark}, an expert-annotated benchmark of 1,000 instances from 1,000 papers drawn from a source pool spanning 40 computer science subdomains, which evaluates both decisions on the same papers. Each instance pairs an ablation-free research context with the paper's 2--6 reference ablation objectives for Task~1; one of these objectives comes with a reference design and ten weighted, target-specific rubric items for Task~2. Task~1 is scored by one-to-one semantic matching with a specificity term, and Task~2 by the weighted share of rubric items that a design satisfies.

On a fixed 200-instance evaluation subset of \benchmark, \oursmodel raises Qwen-3-8B from 45.8 to 59.2 on Task~1 and from 51.8 to 67.8 on Task~2. It outperforms every evaluated open-source model released before it on both tasks, including DeepSeek-V3.2, the strongest of them, by 3.9 and 5.5 points. The gains carry over to external benchmarks: on AbGen, \oursmodel scores 3.21, on par with Qwen4-35B-A3B (3.23), and on AblationBench it raises F1@5 over the base model from 0.30 to 0.38. Ablations show that, in joint training, RL from the SFT checkpoint outperforms RL from the base model on both tasks, and that audit-in-the-loop revision matters most for Task~2, whose score drops by 10.3 points without it.

In summary, our contributions are threefold:
\begin{itemize}[leftmargin=*,itemsep=0em]
\item We separate ablation design into deciding what to test (Ablation Objective Identification) and how to test it (Ablation Experiment Synthesis), and release \benchmark, 1,000 expert-annotated instances with reference objectives, reference designs, and ten weighted rubric items each.
\item We build an 80,327-paper post-training corpus by completing each ablation's missing experimental details from the full paper and synthesizing reasoning traces with audit-in-the-loop revision, and train with SFT followed by GRPO with task-specific rewards. We release the corpus.
\item \oursmodel, an 8B model trained with \ours, outperforms all evaluated open-source models released before it on both tasks and transfers to AbGen and AblationBench. We release the models.
\end{itemize}

\section{Related Work}
\paragraph{LLMs for Scientific Research.}
The increasing use of LLMs in scientific discovery has driven progress across many stages of the research pipeline, including literature synthesis~\cite{asai2024openscholarsynthesizingscientificliterature, ding-etal-2026-scirag}, ideation~\cite{si2025can, li-etal-2025-chain-ideas}, scientific coding~\cite{NEURIPS2024_36850592, starace2025paperbenchevaluatingaisability}, law discovery through experimentation~\cite{feng2026alienlab}, writing~\cite{wu2025writingbenchcomprehensivebenchmarkgenerative}, and scientific critique~\cite{xu-etal-2025-llms-identify}.
As these LLM-driven workflows become increasingly end-to-end and automated~\citep{yamada2025aiscientistv2workshoplevelautomated, weng2025cycleresearcher}, the need for rigorous evaluation of fine-grained experimental design choices becomes more pressing. In particular, ablation studies are essential for identifying which components or decisions are causally responsible for observed improvements. \citet{zhao-etal-2025-abgen} introduced AbGen, a benchmark for evaluating LLMs on ablation study design, which evaluates the design of a single ablation study for a given objective. AblationBench~\citep{abramovich2025ablationbench} evaluates whether LM agents can propose the ablations that a paper's authors ran or that its reviewers requested, using LM-based judges. Closer to execution, AblationMage~\citep{sheikholeslami2025ablationmage} uses an LLM to semi-automate ablation experiments for machine learning models, and AutoReproduce~\citep{zhao-etal-2026-autoreproduce} reproduces the experiments described in a paper end to end. These works evaluate ablation planning or automate experiment execution, but none provides training data or a post-training recipe for paper-grounded ablation design. Our work covers both what to ablate and how to ablate it, and provides the training data and post-training recipe.

\paragraph{Post-Training for Non-Verifiable Tasks.}
Post-training for non-verifiable tasks typically requires both high-quality demonstration data for Supervised Fine-Tuning (SFT) and reliable reward signals for Reinforcement Learning (RL)~\cite{Guo_2025, yang2025qwen3technicalreport}. 
Ablation study design poses distinct challenges on both fronts that resist straightforward adaptation of existing methods. 
For SFT, naively prompting LLMs to generate training data yields ``pseudo-ablation'' schemes that propagate logical hallucinations into training \cite{lee-etal-2025-self,wang-etal-2023-scott}, necessitating an audit-in-the-loop mechanism to verify the causal validity of each demonstration. 
For RL, since open-ended tasks lack the verifiable ground truth that RL with verifiable rewards requires~\citep{Guo_2025, jia2025writingzerobridgegapnonverifiable}, recent work has pivoted to rubric-based evaluation~\citep{hashemi-etal-2024-llm} as a source of dense reward signals~\citep{gunjal2026rubrics}, with successful applications in DeepResearch~\citep{shao2025drtulureinforcementlearning} and research plan generation~\citep{goel2025trainingaicoscientistsusing}. However, domain-agnostic rubrics fail to capture the paper-specific constraints that define a rigorous ablation, \ie whether each variant faithfully isolates the intended factor while holding all others fixed. 

\section{Tasks}
\label{sec:tasks}
We formulate ablation design as two tasks that are evaluated independently: Task~1 decides \emph{what} to ablate, and Task~2 designs \emph{how} to ablate a given objective. Both take an ablation-free research context as input; Section~\ref{sec:benchmark_eval} describes the benchmark on which they are evaluated.

\subsection{Task~1: Ablation Objective Identification}
\label{sec:task1}
Given a research context $C$, consisting of the research background, method description, and main experimental results, the model is required to identify a set of ablation objectives $\hat{O} = \{\hat{o}_1, \hat{o}_2, \dots, \hat{o}_m\}$. Each objective is atomic, expressed as a target module paired with one precise research question (\eg the cross-attention fusion module, paired with ``How much does this module contribute to the final performance?''), such that the pair can be addressed through a dedicated ablation experiment. The model is instructed to output the 2--6 most critical objectives. This range covers every reference set in \benchmark and asks the model to prioritize, as researchers do when they can run only a few ablations (Appendix~\ref{app:task1_robustness} reports robustness to this choice). To solve this task, the model must analyze both the proposed method and its empirical evidence to determine which aspects of the approach require further verification, including the necessity of individual components, the effectiveness of particular design choices, and assumptions that are not directly validated by the main experiments.

\paragraph{Automated Evaluation Protocol.}
  Let $O=\{o_1,\dots,o_n\}$ denote the set of reference ablation
  objectives and $\hat{O}$ the objectives
  generated by the model. Since semantically equivalent objectives may differ in
  surface form, we perform one-to-one semantic matching between $\hat{O}$ and
  $O$, where each predicted objective can match at most one reference
  objective and vice versa. An LLM judge assigns each matched pair a score
  $s_{ij}\in\{0,0.5,1\}$, corresponding to no match, partial match, and full
  match. Let $M$ denote the resulting set of matched pairs $(o_i,\hat{o}_j)$. We then compute a recall-style objective match rate:
  \[
  R =
  \frac{1}{|O|}
  \sum_{(o_i,\hat{o}_j)\in M} s_{ij}.
  \]    

  To reward precision as well as coverage, we also score each generated objective for whether it is a specific, paper-grounded ablation rather than a generic template. Let
  $P_{\mathrm{spec}}$ denote the average specificity score over generated objectives, using the same $\{0,0.5,1\}$ scale. The scores come from a second call to the same judge, which sees the research context but not the reference objectives.
  Our final Task~1 Score is:
  $
  100 \cdot
  \left(
  R + 0.5 \cdot (P_{\mathrm{spec}} - 0.70)
  \right).$
  The constant $0.70$ serves as a neutral specificity baseline: outputs above
  this level receive a modest bonus, and generic outputs are penalized.

\subsection{Task~2: Ablation Experiment Synthesis}
\label{sec:task2}
Given a research context $C$ and a specific ablation objective $o$, the model is required to generate a complete ablation design $D$ that is consistent with the original experimental setup and directly addresses $o$. In evaluation, $o$ is the reference objective of a \benchmark instance (Section~\ref{sec:benchmark_eval}), so the two tasks are scored independently.
The generated design $D$ consists of four sections: \emph{(1) Objective:} a concise statement of what the experiment verifies; \emph{(2) Baseline Setup:} the control configuration used for comparison, where all non-target factors are kept fixed; \emph{(3) Variants:} the ablation variants obtained by removing, replacing, or modifying the target component, together with any necessary parameter adjustments; and \emph{(4) Fixed Protocols \& Metrics:} the training constraints, datasets, evaluation settings, and primary metrics shared across all conditions. To solve this task, the model must infer the experimental conditions underlying the original study and synthesize an executable design that isolates the effect of the target factor.

\paragraph{Automated Evaluation Protocol.}
Following recent work on rubric-based evaluation for open-ended generation~\cite{shao2025drtulureinforcementlearning, goel2025trainingaicoscientistsusing}, we adopt a weighted rubric-based protocol for automated assessment. Let $\mathcal{R} = \{r_1, r_2, \dots, r_K\}$ denote the set of evaluation rubrics for a given instance, and let $D$ denote the ablation design generated by the model. Each rubric item $r_i$ is further assigned an importance weight $w_i \in \{3,2,1\}$, corresponding to \emph{Critical}, \emph{Major}, and \emph{Minor} criteria, respectively. Critical items cover the requirements most central to validity, such as changing one factor at a time, using a consistent baseline, and evaluating under a matched setup; Major items capture substantial but less fatal omissions, and Minor items capture refinements. Each instance provides $K = 10$ rubric items with a fixed composition of three Critical, four Major, and three Minor criteria. We evaluate $D$ against $\mathcal{R}$ with an LLM judge. For each instance, the judge receives the target ablation objective, the reference design, and the rubric set, and assesses whether the generated design satisfies each rubric item. Let $s_i \in \{0,0.5,1\}$ denote the score of rubric item $r_i$, for unsatisfied, partially satisfied, and fully satisfied requirements. We report the final \textbf{Task~2 Score} as:
\[
\text{Task~2 Score} = 100 \cdot\frac{\sum_{i=1}^{K} w_i s_i}{\sum_{i=1}^{K} w_i}.
\]

\subsection{\benchmark Evaluation Benchmark}
\label{sec:benchmark_eval}

\begin{table}[t]
\centering
\footnotesize
\setlength{\tabcolsep}{4pt}
\renewcommand{\arraystretch}{1.05}
\begin{tabular}{lr@{\hspace{2.5em}}lr}
\toprule
\multicolumn{2}{l@{\hspace{2.5em}}}{\textbf{Dataset}} & \multicolumn{2}{@{}l}{\textbf{Average Length (words)}} \\
\midrule
Source Papers & 1,000 & Research Context & 525.1 \\
Evaluation Instances & 1,000 & \quad Research Background & 144.5 \\
CS Subdomains & 40 & \quad Methodology & 226.8 \\
Year Range & 2020--2025 & \quad Main Exp. Setup \& Results & 153.8 \\
\textbf{Per Instance} & & Ref. Ablation Objective & 45.8 \\
Ref. Ablation Objectives & 2--6 & Ref. Ablation Design & 677.7 \\
Rubric Items & 10 & \quad Controlled Baseline & 79.0 \\
\quad Critical & 3 & \quad Ablation Variants & 118.2 \\
\quad Major & 4 & \quad Implementation Details & 411.7 \\
\quad Minor & 3 & \quad Interpretive Objective / Expected Outcome & 68.8 \\
\bottomrule
\end{tabular}
\caption{Statistics of \benchmark (1,000 instances).}
\label{tab:benchmark_stats}
\end{table}

\benchmark is an expert-annotated benchmark for paper-grounded ablation design. It contains 1,000 instances, one per source paper, published or posted between 2020 and 2025 and drawn from a source pool spanning 40 computer science subdomains; none of these papers appears in our post-training corpus (Section~\ref{sec:training_corpus}). Each instance has four parts: (i)~an ablation-free research context $C$; (ii)~reference ablation objectives derived from the ablations reported in the paper, two to six per instance, which form the Task~1 reference set $O$; (iii)~for one of these objectives, selected by annotators as the most direct test of the paper's central claim, a reference ablation design, so that this objective serves as the Task~2 input $o$ and the design as its reference; and (iv)~ten expert-annotated rubric items for that design (Section~\ref{sec:task2}). Nine experts, including two authors, construct the instances from the source papers. Table~\ref{tab:benchmark_stats} summarizes the statistics of \benchmark.

\section{\ours Post-Training Corpus}
\label{sec:training_corpus}
\begin{figure*}[t]
    \centering
    \includegraphics[width=1.0\textwidth]{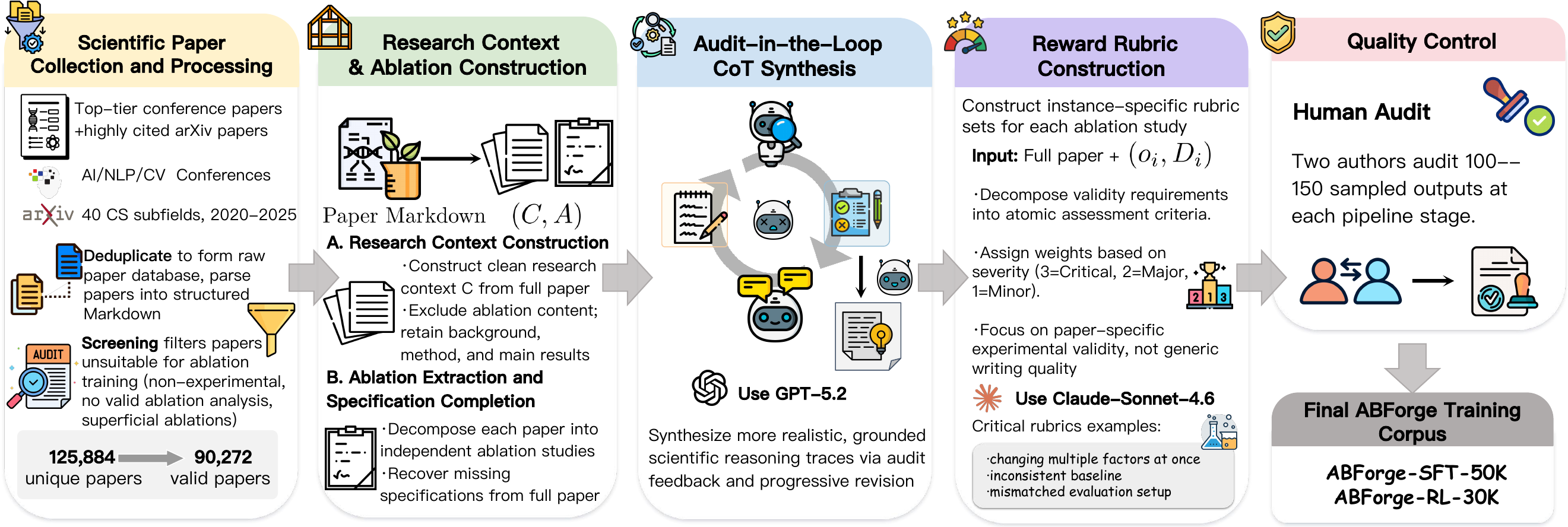}\\

    \caption{Construction of the \ours corpus (Section~\ref{sec:training_corpus}), from left to right. We screen 125,884 papers down to 90,272 with substantive ablations, and split each into an ablation-free research context $C$ and ablation studies $(o_i, D_i)$, recovering missing details from the full paper. A generator drafts a reasoning trace from the task input alone, then revises it for up to three rounds using an auditor's feedback and the reference annotation. Claude-Sonnet-4.6 writes a weighted reward rubric for each study, and two authors audit sampled outputs at each stage. The final corpus covers 80,327 papers, split into \sftdata and \rldata.}
    \label{fig:train_data_pipeline}
\end{figure*}

This section describes how we build the \ours corpus (\autoref{fig:train_data_pipeline}). We synthesize the data with GPT-5.2 and DeepSeek-V4-Flash, which normalizes the Task~1 research questions, and write the reward rubrics with Claude-Sonnet-4.6.

\subsection{Scientific Paper Collection and Processing}
We construct the source corpus from two complementary channels: (1) accepted papers from top-tier venues in AI, NLP, and computer vision, and (2) highly cited arXiv preprints covering all 40 computer science subdomains from 2020 to 2025 (Appendix~\ref{app:cs_subdomains}). 
We then convert each paper into structured Markdown with MinerU OCR~\citep{niu2025mineru25decoupledvisionlanguagemodel}. This parsing step preserves the document hierarchy, including section boundaries, tables, and figure captions, which is critical for later identifying ablation-related evidence and reconstructing experimental context.
We then screen the corpus with GPT-5.2 and discard papers that (1) are primarily non-experimental, such as surveys or purely theoretical work; (2) report only overall benchmark performance without any ablation or component analysis; or (3) include only superficial ablations that do not test substantive design choices. After screening, 90,272 papers remain (Appendix~\ref{app:data_volume_summary}). 

\begin{figure*}[t]
    \centering
    \includegraphics[width=0.95\textwidth]{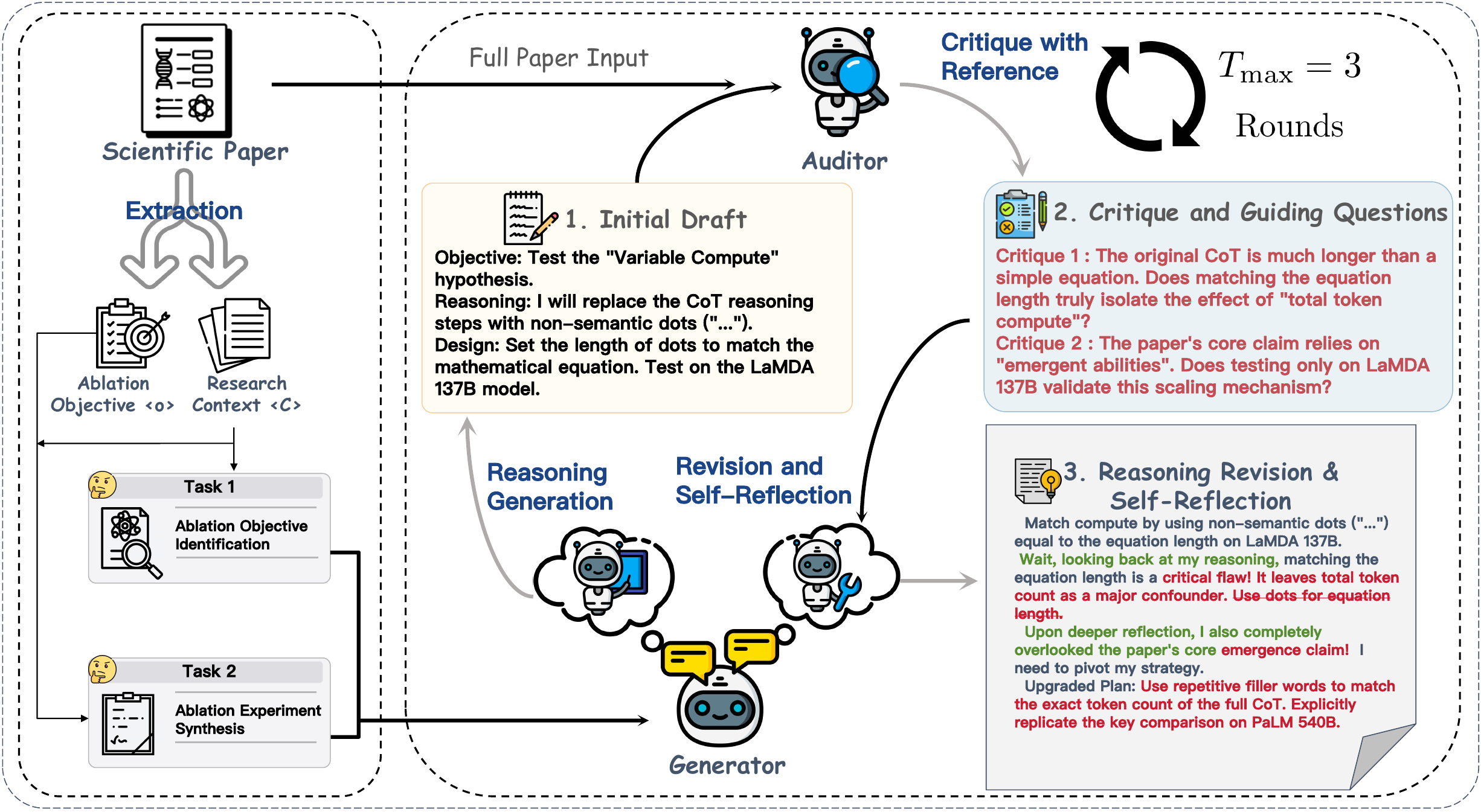}\\

    \caption{Overview of the SFT data synthesis framework in Section~\ref{sec:cot_data}. A generator drafts a reasoning trace and an ablation design, an auditor provides paper-grounded critique and guiding questions, and the generator revises the draft using this feedback and the reference annotation. The final revised traces are used as SFT targets. The running example is a Task~2 instance from the chain-of-thought prompting paper. }
    \label{fig:sft_data_synthesis_framework}
\end{figure*}
\subsection{Research Context and Ablation Construction}
\label{sec:context}
For each valid paper, we construct a pair $(C, A)$, where $C$ denotes the cleaned research context with all ablation-related content removed, and $A = \{A_i\}_{i=1}^{m}$ denotes the list of contextualized ablation studies extracted from the paper. Specifically:

\paragraph{Research Context Construction.}
We instruct GPT-5.2 to rewrite each paper into a research context $C$ that keeps the information needed for experimental reasoning but removes all ablation content and conclusions. $C$ contains: (1) a summarized research background describing the motivation and problem setting; (2) a cleaned methodology section that retains the core model design and algorithmic details; and (3) the main experimental setup and benchmark comparisons, excluding ablation analyses.

\paragraph{Ablation Extraction and Completion.}
A paper typically reports several ablation studies, so we decompose its ablation content into a list of studies $A_i = (o_i, D_i)$, where $o_i$ is the ablation objective and $D_i$ the reference design. Because ablation sections often report only what was changed and what happened, we perform \textit{ablation specification completion}: for each study, GPT-5.2 traces the full paper to recover the baseline configuration, implementation details, training protocol, datasets, and metrics needed for a complete design. 

\subsection{Audit-in-the-Loop CoT Synthesis}
\label{sec:sft}\label{sec:cot_data}
Papers report ablations but rarely the reasoning behind them, so we synthesize CoT rationales for SFT with an audit-in-the-loop pipeline (Figure~\ref{fig:sft_data_synthesis_framework}).

GPT-5.2 serves as both generator and auditor. The generator first drafts a rationale from the task input alone, $C$ for Task~1 and $(C, o)$ for Task~2. The auditor, which sees the full paper and the reference annotation, identifies unsupported assumptions, missing implementation constraints, hidden confounders, and deviations from the true ablation intent. It returns feedback and guiding questions. The generator then revises its rationale using this feedback and the reference annotation, so that the final trace reaches the reference answer, for at most $T_{\max}=3$ rounds. The SFT target is the final revised trace followed by the answer.

\subsection{Reward Rubric Construction}
\label{sec:rubric_construction}
To support reliable automated assessment for Task~2 RL training, we further construct an instance-specific reward rubric for each ablation study. Given a supervision instance $(C, o_i, D_i)$, our goal is to derive a rubric set $\mathcal{R}_i = \{r_{i1}, r_{i2}, \dots, r_{iK}\}$ that captures the core requirements a valid ablation design should satisfy for that specific objective.
Claude-Sonnet-4.6 generates rubric candidates from the full paper and the completed reference ablation study $(o_i, D_i)$. It is instructed to decompose the validity of the target ablation design into a small set of atomic assessment criteria, where each criterion corresponds to one experimentally meaningful requirement.
Each reward rubric uses the same Critical/Major/Minor weighting as the evaluation rubrics (Section~\ref{sec:task2}); Appendix~\ref{app:rl_rubric_example} shows an example. 

\subsection{Quality Control and Final Corpus}
\label{sec:quality_control}
Two authors independently audit 100--150 randomly sampled outputs at each pipeline stage and resolve disagreements through discussion. Acceptance rates range from 86.7\% to 95.0\%, with $\kappa$ between 0.74 and 0.82 (Appendix~\ref{app:human_audit}). Each of the 80,327 papers in the final corpus yields two examples: a Task~1 example (context $\to$ the paper's full set of reference objectives) and a Task~2 example (context and one objective $\to$ its completed design). We split the papers at random into \sftdata (50,327 papers) and \rldata (30,000). After filtering and holding out small validation sets, the SFT set contains 40,597 Task~1 and 36,508 Task~2 examples, and the RL set 28,447 and 29,900 (Appendix~\ref{app:training_details}). Corpus statistics are in \autoref{tab:final_corpus_stats}, and example trajectories in Appendix~\ref{app:case_studies}.

\section{Post-Training \oursmodel}
\label{sec:post_training}

We adopt a two-stage post-training pipeline, SFT followed by
RL, to jointly train a single model, \oursmodel, across both tasks. In
each stage, Task~1 and Task~2 examples are mixed at an approximately 1:1
ratio; during RL, each instance is routed to its
corresponding task-specific reward. We also report two single-stage
variants: SFT only, the final SFT checkpoint, and RL only, which
applies the same GRPO procedure directly to Qwen-3-8B. Task-specific
variants train a separate model for each task (Section~\ref{sec:ablation}).

\subsection{SFT Cold Start}
\label{sec:sft_stage}

We fine-tune the base model for one epoch on the mixed Task~1 and Task~2 revised reasoning traces in \sftdata (Section~\ref{sec:cot_data}).

\subsection{Reward-based Reinforcement Learning}
\label{sec:rl_stage}

We further optimize the shared policy with GRPO~\citep{shao2024deepseekmathpushinglimitsmathematical} (Appendix~\ref{app:grpo}) on mixed Task~1 and Task~2 instances from \rldata, using task-specific reward signals. DeepSeek-V4-Flash is the reward judge for both tasks. For Task~1, it matches generated and reference objectives one-to-one and scores how paper-specific each generated objective is:
\[
R_{\text{match}}
=
\frac{\sum_{(i,j) \in M} v_i \, s_{ij} \, q_j}
{\sum_{i} v_i},
\]
where $M$ and $s_{ij}$ are the matching and match scores of Section~\ref{sec:task1}, $q_j \in \{0,0.5,1\}$ is the specificity of generated objective $j$, and $v_i \in \{2,3\}$ up-weights reference objectives that are core to the paper's main claim.
 For Task~2, we use a rubric-based reward to assess whether the generated ablation design is controlled, executable, and faithful to the source-paper setup. Specifically, we score $D$ against the reward rubric $\mathcal{R} = \{r_1, \dots, r_K\}$ of its objective (Section~\ref{sec:rubric_construction}), with the item weights $w_i$ of Section~\ref{sec:task2} (alternatives are compared in Section~\ref{sec:ablation}). The judge writes a critique before assigning scores. For each rubric $r_i \in \mathcal{R}$, the judge evaluates the generated design $D$ under context $C$ and returns a score $J(r_i, D, C) \in \{0,0.5,1\}$. The rubric reward is then computed as a weighted normalized score:
\[
R_{\text{rubric}}
=
\frac{\sum_{r_i \in \mathcal{R}} w_i \, J(r_i, D, C)}
{\sum_{r_i \in \mathcal{R}} w_i}.
\]
Both tasks additionally use deterministic structural controls to discourage malformed or unnecessarily verbose outputs. For Task~2, the final reward is $R_{\text{total}}
=
\max\left(0,\,
R_{\text{rubric}} - P_{\text{rule}}
\right).$ Detailed reward definitions, penalty terms, and hyperparameters are provided in Appendix~\ref{app:training_details}. RL is early-stopped at update 200, and end-to-end post-training takes about 1.8K H100 GPU-hours.

\section{Experiments}
We evaluate all systems on \benchmark (Section~\ref{sec:benchmark_eval}). Post-training implementation details are provided
in Appendix~\ref{app:training_details}.

\begin{table*}[t]
\centering
\small
\setlength{\tabcolsep}{3pt}
\renewcommand{\arraystretch}{1.05}

\begin{tabularx}{\textwidth}{
  >{\raggedright\arraybackslash}X
  c
  *{7}{c}
}
\toprule
& & \multicolumn{4}{c}{\textbf{AbGen}}
& \multicolumn{3}{c}{\textbf{\benchmark}} \\
\cmidrule(lr){3-6}\cmidrule(l){7-9}
\textbf{Model}
& \textbf{Release}
& \textbf{Importance}
& \textbf{Faithfulness}
& \textbf{Soundness}
& \textbf{Overall}
& \textbf{Task 1}
& \textbf{Task 2}
& \textbf{Average} \\
\midrule
\multicolumn{9}{c}{\emph{Proprietary Models}} \\
Claude-Opus-5.5              & 2026-09 & 4.28 & 3.23 & 3.75 & 3.95 & 75.0 & 81.1 & \textbf{78.05} \\
GPT-6-Sol                    & 2026-09 & 4.27 & 3.26 & 4.00 & 4.20 & 59.7 & 77.4 & 68.55 \\
Claude-Sonnet-4.6            & 2026-02 & 3.79 & 2.85 & 3.16 & 3.31 & 61.5 & 71.4 & 66.45 \\
GPT-6-Luna                   & 2026-09 & 4.15 & 3.31 & 3.92 & 4.03 & 55.9 & 74.8 & 65.35 \\
Gemini-3-Flash-Preview       & 2025-12 & 3.51 & 2.64 & 2.97 & 3.08 & 56.3 & 60.9 & 58.60 \\
Gemini-3.1-Pro-Preview       & 2026-02 & 3.55 & 2.73 & 3.01 & 3.16 & 55.1 & 61.7 & 58.40 \\

\midrule
\multicolumn{9}{c}{\emph{Open-Source Models}} \\
DeepSeek-V4.1-Flash          & 2026-09 & 4.08 & 2.88 & 3.61 & 3.67 & 63.0 & 74.3 & \uline{68.65} \\
Qwen4-35B-A3B                & 2026-12 & 3.73 & 2.75 & 3.11 & 3.23 & 62.2 & 68.0 & 65.10 \\
DeepSeek-V3.2                & 2025-12 & 3.58 & 2.93 & 3.06 & 3.15 & 55.3 & 62.3 & 58.80 \\
DeepSeek-R1-0528             & 2025-05 & 3.52 & 2.76 & 2.87 & 3.07 & 51.9 & 60.6 & 56.25 \\
Qwen-3.5-9B                  & 2026-03 & 3.35 & 2.61 & 2.98 & 3.04 & 51.2 & 57.6 & 54.40 \\
Qwen-3-32B                   & 2025-04 & 3.47 & 2.38 & 2.73 & 2.86 & 52.3 & 56.3 & 54.30 \\
Gemma-3-12B                  & 2025-03 & 3.32 & 2.54 & 2.74 & 2.69 & 53.6 & 53.7 & 53.65 \\
Qwen-3-30B-A3B               & 2025-04 & 3.42 & 2.39 & 2.81 & 2.84 & 53.7 & 51.5 & 52.60 \\
Llama-4-Maverick             & 2025-04 & 3.31 & 2.72 & 2.76 & 2.83 & 49.5 & 48.0 & 48.75 \\
Llama-4-Scout                & 2025-04 & 3.09 & 2.31 & 2.62 & 2.70 & 46.7 & 45.1 & 45.90 \\

\midrule
\multicolumn{9}{c}{\emph{\ours{} Post-Training}} \\
\rowcolor{cFull}
\textbf{\oursmodel{} (Full)} & 2026-06 & 3.61 & 2.73 & 3.10 & 3.21 & 59.2 & 67.8 & 63.50 \\
\oursmodel{} (RL only)       & 2026-06 & 3.22 & 2.45 & 2.82 & 2.81 & 53.8 & 61.3 & 57.55 \\
\oursmodel{} (SFT only)      & 2026-06 & 3.52 & 2.34 & 2.65 & 2.73 & 40.5 & 57.6 & 49.05 \\
Qwen-3-8B (Base)             & 2025-04 & 3.32 & 2.44 & 2.89 & 2.86 & 45.8 & 51.8 & 48.80 \\
\bottomrule
\end{tabularx}

\caption{
Automated evaluation on AbGen (1--5) and a fixed 200-instance
evaluation subset of \benchmark (Task~2: 0--100).
AbGen Overall is judged independently of the other three dimensions.
All AbGen scores are produced by a single judge
(Qwen4-35B-A3B).
Baselines use the official temperature-1.0 decoding and the
\oursmodel rows use greedy decoding (Section~\ref{sec:main_findings}).
\textbf{Bold}: best \benchmark score overall;   
\uline{underline}: best among open-source models, including \oursmodel.
}
\label{tab:auto_eval}
\label{tab:auto-main}
\end{table*}

\subsection{Evaluation Setup}
\label{sec:eval_setup}
We score both tasks with an LLM judge and validate it against human scores~\citep{wang-etal-2024-revisiting, zhao2025sciarena, zhao-etal-2025-abgen, ma-etal-2025-judging}. Two authors and two external experts blindly scored the outputs of five systems on 200 \benchmark instances, using the same criteria as the automated protocol; each output was scored by two annotators (Cohen's $\kappa=0.76$), and disagreements were resolved by discussion. We report scores from the open-weight Qwen4-35B-A3B with thinking enabled. Its instance-level correlation with the human consensus is 0.837, close to the best candidate judge, Claude-Sonnet-4.6 (0.846), and the system-level scores of the two judges correlate at 0.959 on Task~1 and 0.985 on Task~2 (Appendix~\ref{app:judge-validation}). Two authors also checked the Task~2 rubrics (Appendix~\ref{app:rubric_check}). Automated results use the same 200 instances; prompts and further details are in Appendices~\ref{app:prompts} and~\ref{app:eval_method}.

\subsection{Main Findings}
\label{sec:main_findings}

Table~\ref{tab:auto_eval} reports automated results for 20 systems. The full SFT$\to$RL pipeline improves Qwen-3-8B from 45.8 to 59.2 on Task~1 and from 51.8 to 67.8 on Task~2. \oursmodel outperforms every evaluated open-source model released before it (next best: DeepSeek-V3.2 with 55.3 and 62.3) and both Gemini models. Paired bootstrap 95\% intervals exclude zero for its gains over the base model, both single-stage variants, and three larger open-source models (Appendix~\ref{app:stat_uncertainty}). Human scores confirm these gains: on the 200 human-evaluated instances, \oursmodel reaches 60.4 on Task~1 and 61.2 on Task~2, compared with 38.5 and 38.2 for the base model and 62.2 and 59.6 for GPT-5.4 (Table~\ref{tab:human_eval}). Two authors blind to rubrics and scores also judge 62\% of \oursmodel designs scientifically valid, compared with 40\% for the base model ($\kappa=0.74$). Under the Claude-Sonnet-4.6 judge, Task~1 match scores rise by 4.8 points on each paper's primary objective and by 11.6 on its other objectives, and Task~2 gains span all rubric tiers: +16.8 on Critical, +18.0 on Major, and +28.8 on Minor items (Appendix~\ref{app:importance_stratified}).

The gains transfer to external benchmarks: on AbGen,\footnote{We use AbGen's  generation prompt and 1{,}024-token budget,  with Qwen4-35B-A3B judging all systems; the original leaderboard uses GPT-4.1-mini. Baselines use the official temperature of 1.0; \oursmodel uses greedy decoding. For AblationBench, we use the AuthorAblation test set and ask for $k=5$ ablations.} \oursmodel scores 3.21, on par with Qwen4-35B-A3B (3.23) and above DeepSeek-V3.2 (3.15) and Qwen-3.5-9B (3.04), and on AblationBench it raises F1@5 over the base model from 0.30 to 0.38, close to the 0.39--0.40 that its authors report for GPT-5.4.

\begin{table}[t]
\centering
\footnotesize
\setlength{\tabcolsep}{3.2pt}
\renewcommand{\arraystretch}{1.06}
\begin{tabular}{p{0.43\columnwidth}cc}
\toprule
\textbf{Setting}
& \textbf{Task~1 Score} 
& \textbf{Task~2 Score} \\
\midrule

Qwen-3-8B (Base)
& 45.8
& 51.8 \\

\midrule
\multicolumn{3}{l}{
\emph{Unified model} ($\Delta$: vs.\ Base)
} \\

\rowcolor{cOurs}
\oursmodel (SFT only)
& 40.5 {\scriptsize \textcolor{blue}{(-5.3)}}
& 57.6 {\scriptsize \textcolor{red}{(+5.8)}} \\

\rowcolor{cOurs}
\oursmodel (RL only)
& 53.8 {\scriptsize \textcolor{red}{(+8.0)}}
& 61.3 {\scriptsize \textcolor{red}{(+9.5)}} \\

\rowcolor{cFull}
\textbf{\oursmodel}
& 59.2 {\scriptsize \textcolor{red}{(+13.4)}}
& 67.8 {\scriptsize \textcolor{red}{(+16.0)}} \\

\midrule
\multicolumn{3}{l}{
\emph{Task-specific models} ($\Delta$: vs.\ unified counterpart)
} \\

\rowcolor{cOurs}
Task-specific (SFT only)
& 40.7 {\scriptsize \textcolor{red}{(+0.2)}}
& 56.9 {\scriptsize \textcolor{blue}{(-0.7)}} \\

\rowcolor{cOurs}
Task-specific (RL only)
& 55.7 {\scriptsize \textcolor{red}{(+1.9)}}
& 70.4 {\scriptsize \textcolor{red}{(+9.1)}} \\

\rowcolor{cOurs}
Task-specific (Full)
& 64.0 {\scriptsize \textcolor{red}{(+4.8)}}
& 67.2 {\scriptsize \textcolor{blue}{(-0.6)}} \\

\midrule
\multicolumn{3}{l}{
\emph{Component removal} ($\Delta$: vs.\ \oursmodel)
} \\

w/o audit-in-the-loop
& 54.3 {\scriptsize \textcolor{blue}{(-4.9)}}
& 57.5 {\scriptsize \textcolor{blue}{(-10.3)}} \\

w/o rule-based penalty
& 59.8 {\scriptsize \textcolor{red}{(+0.6)}}
& 64.6 {\scriptsize \textcolor{blue}{(-3.2)}} \\

\bottomrule
\end{tabular}
\caption{
Ablations on the 200-instance evaluation subset of \benchmark.
$\Delta$ is relative to Base for the unified model, to the
corresponding unified variant for task-specific models, and to
\oursmodel for component removal; red and blue mark increases
and decreases.
}
\label{tab:ablation}
\end{table}

\subsection{Error Analysis and Failure Modes}
\label{sec:error_analysis}

For each task, we manually analyze the 100 lowest-scoring outputs of \oursmodel on the full 1,000-instance \benchmark. An example output is shown in Appendix~\ref{app:final_policy_examples}.

\paragraph{Task~1: Failure modes in ablation objective identification.}
We identify two recurring failure patterns.
\textbf{(1) Missing implicit targets.}
The model often captures explicit architectural components but misses less salient yet important factors, such as training strategies, auxiliary losses, normalization choices, data curation, or module interactions.
\textbf{(2) Over-broad objectives.}
Some outputs pose mechanism-level or reviewer-style follow-up questions instead of concrete ablation units tied to the paper's claims, which are too coarse for a controlled test.

\paragraph{Task~2: Failure modes in ablation experiment synthesis.}
Among these low-scoring outputs, we identify three recurring
weaknesses.
\textbf{(1) Under-specified controls.}
The model often fails to state which factors must be held constant, leaving causal attribution ambiguous.
\textbf{(2) Over-expanded designs.}
Some designs add variants or comparisons beyond the target, or grow into a broader research plan, which dilutes the test of the given objective.
\textbf{(3) Unsupported assumptions.}
The model sometimes introduces implementation choices, evaluation settings, or auxiliary checks that are reasonable but not grounded in the source paper.

\subsection{Ablation Studies}
\label{sec:ablation}

Table~\ref{tab:ablation} examines the contributions of post-training stages and key training components, and compares unified training with task-specific specialists.

\paragraph{Training stages and components.}
For the unified model, SFT alone improves Task~2 by 5.8
points over the base model but lowers Task~1 by 5.3 points,
whereas RL-only training improves the two tasks by 8.0 and
9.5 points, respectively. Initializing joint RL from the
mixed SFT model yields the best unified results, further
improving over RL-only training by 5.4 points on Task~1 and
6.5 points on Task~2. SFT thus provides an effective initialization for joint RL. Removing audit-in-the-loop revision lowers
Task~1 and Task~2 by 4.9 and 10.3 points, showing that
audit-guided revision benefits both tasks and is especially
important for experiment synthesis. Removing the rule-based
penalty lowers Task~2 by 3.2 points and leaves Task~1 nearly
unchanged (+0.6), so structural constraints mainly benefit
experiment synthesis. Under the Claude-Sonnet-4.6 judge, replacing the 3/2/1 reward weights with uniform or 5/3/1 weights lowers Task~2 by 11.7 and 6.2 points (Appendix~\ref{app:rubric_sensitivity}).

\paragraph{Task-specific training.}
We compare the unified model with specialists trained separately on each task (Appendix~\ref{app:training_details}). After the full pipeline, the unified model matches the specialist on Task~2 (67.8 vs.\ 67.2), while the Task~1 specialist reaches 64.0 (vs.\ 59.2); Appendix~\ref{app:stat_uncertainty} reports paired bootstrap intervals. The Task~2 specialist scores 70.4 after RL only, 9.1 points above the unified RL-only model, and 67.2 after the full pipeline.

\subsection{General Capability Retention}
\label{sec:general_retention}
\begin{table}[t]
\centering
\footnotesize
\setlength{\tabcolsep}{5pt}
\renewcommand{\arraystretch}{1.06}
\begin{tabular}{lcccc}
\toprule
\textbf{Benchmark} & \makecell{\textbf{Qwen-3-8B}\\\textbf{(Base)}} & \makecell{\textbf{\oursmodel}\\\textbf{(SFT only)}} & \makecell{\textbf{\oursmodel}\\\textbf{(RL only)}} & \textbf{\oursmodel} \\
\midrule
MMLU (5-shot, log-likelihood) & 74.83 & \textbf{75.26} & 74.88 & \uline{75.19} \\
GPQA-Diamond (0-shot, log-likelihood) & 32.83 & \textbf{37.88} & 32.83 & \uline{36.36} \\
MATH (Minerva 4-shot) & \textbf{47.12} & 43.72 & \uline{46.40} & 43.42 \\
IFEval (instruction / prompt, strict) & \textbf{39.0 / 25.0} & 31.1 / 16.5 & \uline{38.0 / 23.8} & 30.9 / 17.4 \\
\bottomrule
\end{tabular}
\caption{General benchmark accuracy (\%) before and after post-training. \textbf{Bold}: best; \uline{underline}: second best.}
\label{tab:general_retention}
\end{table}

Table~\ref{tab:general_retention} compares \oursmodel with the base model on MMLU~\citep{hendrycks2021mmlu}, GPQA-Diamond~\citep{rein2024gpqa}, MATH~\citep{hendrycks2021math}, and IFEval~\citep{zhou2023ifeval}. Post-training does not lower MMLU (+0.4) or GPQA-Diamond (+3.5), while MATH drops by 3.7 points and IFEval by 8.1 (instruction-level) and 7.6 (prompt-level) points. The RL-only model stays within 1.2 points of the base model on all four benchmarks, so the drop comes from the SFT stage.

\section{Conclusion}
In this work, we show that paper-grounded ablation design is a viable post-training target for LLMs. Beyond the overall gains of \ours, our results highlight two main takeaways: effective supervision comes from audit-guided critique and revision rather than plain chain-of-thought alone, and effective reinforcement learning benefits from importance-weighted rubric rewards together with rule-based penalties, which matter most for experiment synthesis. Overall, our findings point to scientifically grounded post-training as a promising path toward more reliable experimental reasoning in research workflows.

\section*{Limitations}
Our benchmark and corpus cover AI, NLP, and computer vision papers and highly cited arXiv papers across 40 computer science subdomains; extending the pipeline to other experimental sciences is a natural next step. \benchmark uses the ablations reported in each paper as references, so assessing valuable ablations that the authors did not run calls for an expert-judged protocol. As with other benchmarks built from public papers, evaluated models may have seen some source papers during pretraining~\citep{deng-etal-2024-investigating}, and regularly adding newly published papers would reduce this exposure.

\bibliographystyle{unsrtnat}
\bibliography{custom}

\newpage
\appendix

\definecolor{PromptBorder}{RGB}{78,72,126}
\definecolor{PromptTitleBg}{RGB}{214,207,241}
\definecolor{PromptBodyBg}{RGB}{246,244,251}

\newtcolorbox{promptbox}[1][]{
  enhanced,
  breakable,
  shrink break goal=24pt,
  colback=PromptBodyBg,
  colframe=PromptBorder,
  boxrule=1.0pt,
  arc=2pt,
  left=5pt,
  right=5pt,
  top=5pt,
  bottom=7pt,
  colbacktitle=PromptTitleBg,
  coltitle=black,
  fonttitle=\bfseries\small,
  title=#1,
  toptitle=4pt,
  bottomtitle=4pt,
}

\definecolor{CaseBorder}{RGB}{88,104,128}
\definecolor{CaseTitleBg}{RGB}{223,231,241}
\definecolor{CaseBodyBg}{RGB}{247,249,252}

\newtcolorbox{casebox}[1][]{
  enhanced,
  breakable,
  shrink break goal=24pt,
  colback=CaseBodyBg,
  colframe=CaseBorder,
  boxrule=1.0pt,
  arc=2pt,
  left=5pt,
  right=5pt,
  top=5pt,
  bottom=7pt,
  colbacktitle=CaseTitleBg,
  coltitle=black,
  fonttitle=\bfseries\small,
  title=#1,
  toptitle=4pt,
  bottomtitle=4pt,
}

\renewcommand{\cmark}{\textcolor{green!50!black}{\ding{51}}}

\section{Evaluation Protocol}
\label{app:eval_method}

This section describes how model outputs are scored and how the automated judge is validated against human scores. Automated judges and human annotators apply the same task definitions and grading criteria.

\subsection{Rubric Check}
\label{app:rubric_check}
Two authors checked 500 rubric items from 50 \benchmark instances. Their blind importance tiers agree with the released tiers ($\kappa=0.72$), and 94\% of the controls they listed as necessary are covered by a Critical or Major item.

\subsection{Automated Evaluation and Judge Instructions}
\label{app:automated_eval}
We perform large-scale evaluation using the LLM-as-a-judge paradigm. To select a reliable evaluator, we compare multiple frontier candidate models on the human-evaluated subset and quantify their alignment with the human consensus using LLM-human correlation. Among all candidate evaluators, Claude-Sonnet-4.6 exhibits the highest LLM-human correlation on the human-evaluated subset. For the reported results we use the open-weight Qwen4-35B-A3B with thinking enabled, whose scores closely track those of Claude-Sonnet-4.6 (Appendix~\ref{app:judge-validation}), so that the evaluation can be reproduced without proprietary APIs; the Claude-Sonnet-4.6 scores of the released systems are provided with the benchmark.

For Task~1, the judge performs semantic matching between the generated objectives and the reference ablation objectives, and computes the final Task~1 Score. 
For Task~2, it evaluates the generated ablation design against the evaluation rubric $\mathcal{R}$ and computes the final Task~2 Score as the weighted satisfaction rate over the rubric set.

\paragraph{Judge inputs and scoring conventions.}
The two evaluation judges operate on deliberately restricted inputs. For Task~1, the matching call receives only the reference objective set and the generated objectives, and the specificity call receives only the generated objectives and the first 8,000 characters of the research context. The Task~2 judge receives the ablation objective, the reference design, the rubric set, and the generated design; the reference design anchors paper-consistency judgments, and the judge does not see the full paper. Rubric items whose judge scores cannot be parsed are excluded from both the numerator and the denominator of the Task~2 Score, and missing per-bullet specificity scores in Task~1 default to 0.5.

\paragraph{Judge instructions.}
\label{app:judge_eval_protocol}

In automated evaluation, the judge prompts (Appendix~\ref{app:eval_judge_prompts}) and the target-specific rubrics prioritize \emph{scientific faithfulness} over surface-level plausibility. In particular, they direct the judge to:

\begin{itemize}[leftmargin=1.5em,itemsep=0.2em,topsep=0.2em]
    \item focus on whether the output identifies the correct underlying ablation objective rather than merely a loosely related idea;
    \item treat semantically equivalent formulations as correct for Task~1, even when the wording differs from the reference annotation;
    \item reward controlled and well-specified comparisons rather than broad or loosely structured experiment lists;
    \item treat partial satisfaction conservatively when essential implementation details, control conditions, or evaluation settings are missing.
\end{itemize}

\subsection{Validation of the Automated and Reward Judges}
  \label{app:judge-validation}

  We measure the instance-level correlation between each LLM judge and the
  human consensus scores on the 200 human-evaluated \benchmark instances
  (Table~\ref{tab:judge-validation}). All judges score the same outputs against
  the same rubrics. Table~\ref{tab:human_eval} reports the human scores of the
  five systems.

\begin{table}[H]
\centering
\small
\setlength{\tabcolsep}{3pt}
\renewcommand{\arraystretch}{1.06}
\begin{tabular}{llcc}
\toprule
\textbf{Category} & \textbf{Model} & \textbf{Task~1 Score} & \textbf{Task~2 Score} \\
\midrule
\rowcolor{cClosed}
\textbf{Proprietary} & GPT-5.4 & \textbf{62.2} & \uline{59.6} \\
\midrule
\rowcolor{cOpen}
& DeepSeek-R1-0528 & 51.8 & 53.2 \\
\rowcolor{cOpen}
& Qwen-3-32B & 50.3 & 49.6 \\
\rowcolor{cOpen}
\multirow{-3}{*}{\textbf{Open-source}} & Qwen-3-8B (Base) & 38.5 & 38.2 \\
\midrule
\rowcolor{cFull}
\textbf{Ours} & \textbf{\oursmodel} & \uline{60.4} & \textbf{61.2} \\
\bottomrule
\end{tabular}
\caption{Human scores (0--100) of the five human-evaluated systems on 200 \benchmark instances.}
\label{tab:human_eval}
\end{table}

  \begin{table}[H]
  \centering
  \small
  \setlength{\tabcolsep}{4pt}
  \begin{tabular}{lc}
  \toprule
  LLM judge & \makecell{Instance-level corr.\\w/ human $\uparrow$} \\
  \midrule
  \multicolumn{2}{l}{\emph{Automated evaluation judge}} \\
  \quad Claude-Sonnet-4.6 (reference)      & \textbf{0.846} \\
  \quad Qwen4-35B-A3B                 & 0.837 \\
  \quad GPT-5.2                       & 0.813 \\
  \quad DeepSeek-V4-Pro               & 0.785 \\
  \midrule
  \multicolumn{2}{l}{\emph{RL reward judge}} \\
  \quad DeepSeek-V4-Flash (ours)      & 0.797 \\
  \quad Qwen-3-32B                    & 0.734 \\
  \bottomrule
  \end{tabular}
  \caption{Instance-level correlation between LLM judges and human scores.}
  \label{tab:judge-validation}
  \end{table}

  Claude-Sonnet-4.6 correlates best with human scores (0.846), followed by
  Qwen4-35B-A3B (0.837), GPT-5.2 (0.813), and DeepSeek-V4-Pro (0.785). For the
  training-time reward, we use DeepSeek-V4-Flash, whose correlation is 0.797.

\paragraph{Reported judge.} Tables~\ref{tab:auto_eval} and~\ref{tab:ablation} report scores from the open-weight Qwen4-35B-A3B with thinking enabled, using the same judge prompts. Over the 23 systems whose outputs we release, Qwen4-35B-A3B closely tracks Claude-Sonnet-4.6: system-level Pearson (Spearman) correlations are 0.959 (0.964) on Task~1 and 0.985 (0.984) on Task~2, and instance-level Pearson correlations are 0.846 and 0.871. On the five human-evaluated systems, both judges reach a Spearman correlation of 0.90 with the human consensus on each task; the Pearson correlations are 0.987 and 0.889 for Qwen4-35B-A3B and 0.909 and 0.914 for Claude-Sonnet-4.6 on Task~1 and Task~2. Qwen4-35B-A3B does not favor its own outputs: relative to Claude-Sonnet-4.6, it raises its own scores by 0.7 and 6.4 points on Task~1 and Task~2, less than its average increase over the other 22 systems (2.1 and 7.6).

\section{Training Data Construction}
\label{app:data_construction}

This appendix describes the sources, scale, and composition of the \ours corpus (Section~\ref{sec:training_corpus}), followed by synthesis examples.

\subsection{Computer Science Subdomains in the Source Corpus}
\label{app:cs_subdomains}

To ensure broad disciplinary coverage across computer science, our corpus incorporates papers from 40 subdomains defined by the arXiv taxonomy. The covered subdomains are listed in Table~\ref{tab:cs_subdomains}.

\begin{table}[H]
\centering
\small
\setlength{\tabcolsep}{6pt}
\renewcommand{\arraystretch}{1.12}
\begin{tabular}{llll}
\toprule
\textbf{Subdomain} & \textbf{Abbr.} & \textbf{Subdomain} & \textbf{Abbr.} \\
\midrule
Artificial Intelligence & cs.AI & Machine Learning & cs.LG \\
Computation and Language & cs.CL & Mathematical Software & cs.MS \\
Computational Complexity & cs.CC & Multiagent Systems & cs.MA \\
Computational Engineering, Finance, and Science & cs.CE & Multimedia & cs.MM \\
Computational Geometry & cs.CG & Networking and Internet Architecture & cs.NI \\
Computer Science and Game Theory & cs.GT & Neural and Evolutionary Computing & cs.NE \\
Computer Vision and Pattern Recognition & cs.CV & Numerical Analysis & cs.NA \\
Computers and Society & cs.CY & Operating Systems & cs.OS \\
Cryptography and Security & cs.CR & Other Computer Science & cs.OH \\
Data Structures and Algorithms & cs.DS & Performance & cs.PF \\
Databases & cs.DB & Programming Languages & cs.PL \\
Digital Libraries & cs.DL & Robotics & cs.RO \\
Discrete Mathematics & cs.DM & Social and Information Networks & cs.SI \\
Distributed, Parallel, and Cluster Computing & cs.DC & Software Engineering & cs.SE \\
Emerging Technologies & cs.ET & Sound & cs.SD \\
Formal Languages and Automata Theory & cs.FL & Symbolic Computation & cs.SC \\
General Literature & cs.GL & Systems and Control & cs.SY \\
Graphics & cs.GR & Information Retrieval & cs.IR \\
Hardware Architecture & cs.AR & Information Theory & cs.IT \\
Human-Computer Interaction & cs.HC & Logic in Computer Science & cs.LO \\
\bottomrule
\end{tabular}
\caption{Computer Science subdomains covered in the arXiv portion of our source corpus.}
\label{tab:cs_subdomains}
\end{table}

\subsection{Stage-wise Data Volume Summary}
\label{app:data_volume_summary}

Table~\ref{tab:data_volume_summary} lists the input volume, core operation, removed items, and remaining data of each processing stage.

\begin{table}[H]
\centering
\footnotesize
\setlength{\tabcolsep}{6.0pt}
\renewcommand{\arraystretch}{1.06}
\begin{tabular}{
p{0.17\textwidth}
r
p{0.46\textwidth}
r
r
}
\toprule
\textbf{Stage} & \textbf{Input} & \textbf{Processing} & \textbf{Removed} & \textbf{Remaining} \\
\midrule
Raw source collection
& 146,089
& Aggregate papers from top venues and arXiv CS subdomains.
& 0
& 146,089 \\

Paper cleaning / deduplication
& 146,089
& Remove duplicates, broken parses, and unrecoverable records.
& 20,205
& 125,884 \\

Paper suitability screening
& 125,884
& Remove non-experimental, weak-analysis, survey, and ablation-poor papers.
& 35,612
& 90,272 \\

Context decoupling \& evidence extraction
& 90,272
& Build clean context and extract source-grounded ablation evidence.
& 5,184
& 85,088 \\

Ablation objective extraction
& 85,088
& Convert evidence into explicit, usable ablation objectives.
& 2,941
& 82,147 \\

Reward rubric generation
& 82,147
& Generate and filter objective-grounded rubric sets.
& 1,286
& 80,861 \\

Initial draft filtering
& 80,861
& Remove malformed or scientifically weak initial drafts.
& 198
& 80,663 \\

Critique filtering
& 80,663
& Remove critiques lacking actionable scientific guidance.
& 96
& 80,567 \\

Revision filtering
& 80,567
& Remove revisions that fail to improve rigor or coherence.
& 173
& 80,394 \\

Final consistency filtering
& 80,394
& Apply final consistency filtering before corpus release.
& 67
& 80,327 \\

\bottomrule
\end{tabular}
\caption{Stage-wise data volume summary for the training-corpus construction pipeline. The table reports the input volume, core processing step, removed items, and remaining data after each stage. The final retained corpus contains 80,327 instances.}
\label{tab:data_volume_summary}
\end{table}

\subsection{Human Audit of Pipeline Outputs}
\label{app:human_audit}

Table~\ref{tab:artifact_validation} reports the audit results for each pipeline stage (Section~\ref{sec:quality_control}).

\begin{table}[H]
\centering
\footnotesize
\setlength{\tabcolsep}{6pt}
\renewcommand{\arraystretch}{1.05}
\begin{tabular}{lclcc}
\toprule
\textbf{Stage} & \textbf{N} & \textbf{Audit Criteria} & \textbf{Accept. (\%)} & $\boldsymbol{\kappa}$ \\
\midrule
Paper parsing & 120 & Complete, correctly parsed, and usable & 95.0 & 0.82 \\
Paper screening & 150 & Sufficient method and evaluation detail & 91.3 & 0.80 \\
Context and evidence extraction & 100 & Leakage-free, faithful, and sufficient & 93.0 & 0.81 \\
Objective extraction & 150 & Faithful, non-trivial, and not over-specified & 89.3 & 0.77 \\
Reward rubric & 150 & Valid, actionable, and context-grounded & 86.7 & 0.74 \\
Initial draft & 100 & Plausible, complete, and executable & 90.0 & 0.78 \\
Auditor critique & 100 & Identifies real weaknesses and guides revision & 88.0 & 0.76 \\
Revised trace & 100 & Improves rigor while staying coherent & 89.0 & 0.77 \\
Final trajectory & 120 & Consistent, high-quality, and trainable & 92.5 & 0.81 \\
\bottomrule
\end{tabular}
\caption{Human audit of sampled outputs at each pipeline stage. \textbf{Accept.} is the acceptance rate, and $\kappa$ is the agreement between the two auditors.}
\label{tab:artifact_validation}
\end{table}

\subsection{Final Corpus Split and Source Composition}
\label{app:final_corpus_stats}

After the final consistency filtering, we retain 80,327 training instances. We then split the corpus at the paper level into two subsets, yielding \sftdata for supervised fine-tuning and \rldata for reinforcement learning. The paper-level split ensures that examples derived from the same source paper do not appear across both subsets.

Table~\ref{tab:final_corpus_stats} summarizes the final corpus split and its source composition. We report the sizes of the two training subsets together with their exact venue composition, computed from the released corpus metadata. Because our source pool combines arXiv papers spanning 40 CS subdomains with papers from nine major AI/NLP/CV venues, we break down the venue-level counts to provide a compact overview of source diversity.

\begin{table}[H]
  \centering
  \small
  \setlength{\tabcolsep}{8pt}
  \renewcommand{\arraystretch}{1.12}
  \begin{tabular}{lccc}
  \toprule
  \textbf{Feature} & \textbf{\sftdata} & \textbf{\rldata} & \textbf{Total} \\
  \midrule
  \# Training instances & 50,327 & 30,000 & 80,327 \\
  Split strategy & \multicolumn{3}{c}{Paper-level disjoint split} \\
  \midrule
  arXiv   &  8,724 (17.3\%) &  5,103 (17.0\%) & 13,827 (17.2\%) \\
  NeurIPS &  7,872 (15.6\%) &  4,637 (15.5\%) & 12,509 (15.6\%) \\
  CVPR    &  7,261 (14.4\%) &  4,317 (14.4\%) & 11,578 (14.4\%) \\
  EMNLP   &  5,540 (11.0\%) &  3,231 (10.8\%) &  8,771 (10.9\%) \\
  ICLR    &  4,626 (9.2\%)  &  2,717 (9.1\%)  &  7,343 (9.1\%) \\
  ACL     &  4,137 (8.2\%)  &  2,781 (9.3\%)  &  6,918 (8.6\%) \\
  ICML    &  4,057 (8.1\%)  &  2,406 (8.0\%)  &  6,463 (8.0\%) \\
  ICCV    &  3,625 (7.2\%)  &  2,158 (7.2\%)  &  5,783 (7.2\%) \\
  ECCV    &  2,988 (5.9\%)  &  1,775 (5.9\%)  &  4,763 (5.9\%) \\
  NAACL   &  1,497 (3.0\%)  &    875 (2.9\%)  &  2,372 (3.0\%) \\
  \midrule
  Top-venue subtotal & 41,603 (82.7\%) & 24,897 (83.0\%) & 66,500 (82.8\%) \\
  CS subdomain coverage & \multicolumn{3}{c}{40 arXiv CS subdomains} \\
  Final retained corpus & \multicolumn{3}{c}{80,327 synthesized training instances} \\
  \bottomrule
  \end{tabular}
  \caption{Final corpus split and source composition of the \ours corpus. The final retained corpus contains 80,327 synthesized
  training instances (one per source paper), which are split at the paper level into \sftdata and \rldata. Venue-level
  counts are computed exactly from the released corpus metadata.}
  \label{tab:final_corpus_stats}
\end{table}

\Needspace{14\baselineskip}
\subsection{Task~1 Synthesis Example: Ablation Objective Identification}
\label{app:case_task1}\label{app:case_studies}

\begin{casebox}[Task~1 Trajectory --- Stage A: Initial Draft (Generator)]
\footnotesize

\textbf{Think.} \\
I'm analyzing the chain-of-thought prompting paper, which introduces a method to elicit reasoning in large language models by including intermediate natural-language reasoning steps in few-shot exemplars. The core claim is that this simple prompting technique unlocks reasoning abilities that standard input-output prompting cannot, particularly in large models.

Let me first identify the novel mechanisms here. The primary innovation is the structure of the prompt itself: instead of just (input, output) pairs, the exemplars contain (input, chain of thought, output). This allows the model to generate its own reasoning path before producing an answer. The paper also heavily emphasizes that this is an emergent property of scale---only models above roughly 100B parameters benefit consistently.

Now, putting on my hostile reviewer hat, what are the vulnerabilities here? The most immediate doubt is whether the performance gain truly comes from the reasoning process itself, or from some confounding factor. A reviewer might argue that the chain of thought simply provides more tokens, allowing the model to ``think longer'' or allocate more computational steps. Alternatively, perhaps the chain of thought is just activating relevant knowledge stored during pretraining, and the sequential reasoning is epiphenomenal. Another concern is whether the specific linguistic style or content of the manually crafted exemplars matters---maybe the gains are fragile and depend on a particular phrasing. There is also the question of whether the model is genuinely reasoning or just pattern-matching: is it learning to manipulate symbols abstractly, or merely mimicking the surface structure of the exemplars?

These doubts translate into several crucial ablation targets. First, I need to isolate the reasoning content from computational length. If the gain comes from extra token generation alone, then coherent reasoning may be unnecessary. Second, I need to isolate sequential dependency: is the answer actually derived from the generated chain, or could the model produce the answer independently and then generate a plausible rationale? Third, regarding knowledge activation, does the model need to generate the reasoning itself, or could it benefit from simply reading a reasoning trace without producing one? Finally, the scale dependency raises a critical question: what exactly changes at the large-model threshold? Is it that smaller models cannot generate coherent chains, or that they generate them but fail to follow them to correct answers?

\vspace{0.35em}
\textbf{Result.}
\begin{itemize}[leftmargin=1.5em,itemsep=0.1em,topsep=0.12em]
    \item \textbf{Target Module: Chain-of-Thought Content vs.\ Computation Length} \\
    \textbf{Research Question:} Does the performance gain stem from the semantic reasoning content of the chain, or simply from the increased computational steps afforded by extra token generation?
    
    \item \textbf{Target Module: Sequential Reasoning Dependency} \\
    \textbf{Research Question:} Is the final answer causally dependent on the generated chain of thought, or can the model produce the answer independently and only later generate a plausible rationale?
    
    \item \textbf{Target Module: Generative vs.\ Consumptive Reasoning} \\
    \textbf{Research Question:} Does the benefit come from the model actively generating the reasoning steps, or merely from having reasoning steps present in the context?
    
    \item \textbf{Target Module: Abstract Rule Learning vs.\ Surface Pattern Matching} \\
    \textbf{Research Question:} Is the model learning to apply abstract symbolic rules, or is it exploiting surface-level patterns in the chain-of-thought exemplars?
    
    \item \textbf{Target Module: Scale Emergence Mechanism} \\
    \textbf{Research Question:} What aspect of scale enables chain-of-thought reasoning---improved chain generation quality, improved ability to follow the generated chain, or both?
\end{itemize}

\end{casebox}

\begin{casebox}[Task~1 Trajectory --- Stage B: Scientific Audit (Auditor)]
\footnotesize

\textbf{Private Scratchpad.} \\
Step 1: Check completeness. Are all core verification targets covered? \textbf{No.} The draft successfully identifies several important targets, including computation vs.\ reasoning, causal dependency, generalization beyond surface patterning, and the scale-emergence issue. However, a key target is still missing: the draft does not separate the value of \emph{natural-language reasoning} from the value of a \emph{formal intermediate structure} such as equations or symbolic steps. This is a critical vulnerability because the apparent gain might come from helping the model surface the correct formal plan rather than from semantic explanation itself.

Step 2: Check logic. Is the reasoning coherent? \textbf{Yes.} The overall reasoning process is strong, scientifically grounded, and focused at the right macro level. The progression from vulnerability analysis to research questions is natural.

Step 3: Evaluate extra research questions. \textbf{Yes.} The additional questions are scientifically valuable and well aligned with the paper's context.

\vspace{0.35em}
\textbf{Status.} \textbf{FAIL}

\vspace{0.3em}
\textbf{Feedback.} \\
Your vulnerability analysis is strong and captures many of the core confounders that a skeptical reviewer would raise. In particular, you correctly identify the need to test computational confounders, causal dependency, and the nature of the scale effect. The reasoning remains at the right macro level and does not drift into unnecessary execution details.

However, one important distinction is still missing. Your current framing treats ``semantic reasoning'' as a single block, but that may be too coarse. A sharp reviewer could argue that the gain does not come from the natural-language reasoning itself, but from the fact that the chain-of-thought helps the model produce the correct \emph{formal intermediate structure}---for example, the right equation or symbolic plan. In that case, the surrounding language might not be the crucial factor.

You should therefore re-examine the mechanism more carefully: how can we isolate the value of the natural-language semantics from the value of the formal operational plan that the reasoning trace helps produce?

\textbf{Revision To-Do List.}
\begin{itemize}[leftmargin=1.5em,itemsep=0.08em,topsep=0.1em]
    \item Revisit the distinction between semantic reasoning and formal intermediate structure.
    \item Formulate a research question that isolates the value of natural-language reasoning from the value of producing the correct formal plan.
    \item Preserve your strong existing questions on computation and scale, but sharpen the mechanistic framing toward
  semantic--formal integration.
\end{itemize}

\end{casebox}

\begin{casebox}[Task~1 Trajectory --- Stage C: Refined Draft (Generator Revision)]
\footnotesize

\textbf{Think.} \\
I'm analyzing the chain-of-thought prompting paper, which introduces a method to elicit reasoning in large language models by including intermediate natural-language reasoning steps in few-shot exemplars. The core claim is that this simple prompting technique unlocks reasoning abilities that standard input-output prompting cannot, particularly in large models.

Let me first identify the novel mechanisms here. The primary innovation is the structure of the prompt itself: instead of just (input, output) pairs, the exemplars contain (input, chain of thought, output). This allows the model to generate its own reasoning path before producing an answer. The paper also heavily emphasizes that this is an emergent property of scale---only models above roughly 100B parameters benefit consistently.

Now, putting on my hostile reviewer hat, what are the vulnerabilities here? The most immediate doubt is whether the performance gain truly comes from the reasoning process itself, or from some confounding factor. A reviewer might argue that the chain of thought simply provides more tokens, allowing the model to ``think longer'' or allocate more computational steps. Alternatively, perhaps the chain of thought is just activating relevant knowledge stored during pretraining, and the sequential reasoning is epiphenomenal. Another concern is whether the specific linguistic style or content of the manually crafted exemplars matters---maybe the gains are fragile and depend on a particular phrasing. There is also the question of whether the model is genuinely reasoning or just pattern-matching: is it learning to manipulate symbols abstractly, or merely mimicking the surface structure of the exemplars?

These doubts translate into several crucial ablation targets. First, I need to isolate the reasoning content from computational length. Second, I need to isolate sequential dependency: is the answer actually derived from the generated chain, or could the model produce the answer independently and then generate a plausible rationale? Third, regarding knowledge activation, does the model need to generate the reasoning itself, or could it benefit from simply reading a reasoning trace without producing one? Finally, the scale dependency raises a critical question: what exactly changes at the large-model threshold?

But I now realize that my earlier framing bundled \emph{semantic reasoning} and \emph{structured formal planning} together as though they were the same thing. They are not. A chain of thought expressed in natural language often produces a sequence of equations or symbolic operations. That means the apparent gain could come from at least three separable layers: the \textbf{formal operational structure}, the \textbf{semantic explanation} that motivates those steps, and the model's ability to \textbf{map from semantic decomposition to formal execution}.

This changes the analysis substantially. One ablation target must isolate whether the benefit comes from surfacing the correct formal structure even without rich natural-language explanation. Another must test whether natural-language semantics become increasingly important only on harder tasks, where a bare formal plan may be insufficient. And the scale effect may itself be more specific than I first thought: perhaps larger models are not simply better at generating fluent reasoning, but specifically better at converting semantic decomposition into correct formal operations. If so, chain-of-thought prompting helps not just because it produces more language, but because it forces a more reliable semantic-to-formal translation process.

This also sharpens the question of active generation. If semantic-to-formal mapping is the key bottleneck, then the benefit may come from constructing the reasoning trace rather than merely observing one. That is, generation may matter because it actively builds the representation that the answer depends on.

\vspace{0.35em}
\textbf{Result.}
\begin{itemize}[leftmargin=1.5em,itemsep=0.1em,topsep=0.12em]
    \item \textbf{Target Module: Formal Operational Structure vs.\ Semantic Content} \\
    \textbf{Research Question:} Does chain-of-thought prompting improve performance primarily by eliciting the correct sequence of formal operations, or by providing semantic decomposition, and how does this balance shift with task complexity?
    
    \item \textbf{Target Module: Semantic-to-Formal Mapping Capacity} \\
    \textbf{Research Question:} Is the scale-dependent gain specifically driven by improved ability to translate natural-language reasoning into correct formal operations?
    
    \item \textbf{Target Module: Generative Construction vs.\ Representational Availability} \\
    \textbf{Research Question:} Does the benefit come from actively constructing the reasoning trace, or simply from having that trace available during answer generation?
    
    \item \textbf{Target Module: Computation vs.\ Semantics Gradient} \\
    \textbf{Research Question:} Across tasks of different complexity, what is the relative contribution of increased computation versus semantic reasoning content?
    
    \item \textbf{Target Module: Scale Emergence in Semantic--Formal Integration} \\
    \textbf{Research Question:} As model scale increases, is the improvement due to better semantic coherence, better formal step generation, or better integration between the two?
\end{itemize}

\end{casebox}

\begin{casebox}[Task~1 Trajectory --- Stage D: Final Audit Confirmation]
\footnotesize

\textbf{Private Scratchpad.} \\
Step 1: Check completeness. Are all core verification targets covered? \textbf{Yes.} The revised draft now captures the essential verification targets required to validate the paper's claims. In particular, it no longer treats chain-of-thought as a monolithic mechanism, and it explicitly covers the distinction between formal intermediate structure, semantic reasoning content, and token-level computation.

Step 2: Check logic. Is the reasoning coherent and scientifically grounded? \textbf{Yes.} The revised reasoning is more precise than the initial draft and remains logically smooth throughout. The shift from a broad reasoning-vs.-computation framing to a decomposition involving formal structure, semantic content, and semantic-to-formal mapping is well motivated and methodologically meaningful.

Step 3: Evaluate extra research questions. \textbf{Yes.} The additional research questions are not only relevant, but scientifically valuable. In particular, the questions concerning semantic-to-formal mapping capacity and scale emergence in semantic--formal integration go beyond surface target recovery and probe the deeper mechanism underlying the reported gains.

\vspace{0.35em}
\textbf{Status.} \textbf{PASS}

\vspace{0.3em}
\textbf{Feedback.} \\
The revised draft demonstrates strong scientific intuition and clear mechanistic thinking. It captures the essential verification targets while also introducing deeper and highly relevant research questions that sharpen the causal interpretation of the method. No further revision is needed.

\end{casebox}

\Needspace{14\baselineskip}
\subsection{Task~2 Synthesis Example: Ablation Experiment Synthesis}
\label{app:case_task2}

\begin{casebox}[Task~2 Trajectory --- Stage A: Initial Design Draft (Generator)]
\footnotesize

\textbf{Think.} \\
The goal is to deconstruct the core hypothesis: that the \emph{sequential natural-language reasoning} in chain-of-thought prompting is the essential driver of performance gains on GSM8K. We must rule out three primary confounders: (1) the benefit comes from generating the \emph{equation} itself, (2) the benefit comes from \emph{extra computation} in the form of additional generated tokens, and (3) the benefit comes from the chain of thought \emph{activating knowledge} after the fact rather than guiding the reasoning process.

Anchoring in the methodology, the baseline must be standard few-shot prompting with input--output exemplars only, since this establishes the task performance floor without intermediate reasoning. The proposed method is the standard chain-of-thought setup with question, reasoning, and answer. The variants should be designed so that each one alters only the minimal aspect needed to test a given confounder, while keeping the model, exemplar count, dataset, and decoding procedure fixed.

For the primary setting, LaMDA 137B is the most natural anchor because the paper discusses its behavior in detail and reports stable results under multiple exemplar shuffles. GSM8K is the most appropriate benchmark because the reported gain is both large and scientifically central. All conditions should therefore use the same eight exemplar questions, with only the output format changed. The key metric is final-answer accuracy, averaged across multiple exemplar shuffles for robustness.

\vspace{0.35em}
\textbf{Proposed Plan.}

\textbf{Objective:} To test whether the performance gains on GSM8K are specifically caused by sequential natural-language reasoning in chain-of-thought prompting, rather than by equation generation, extra computation, or post-hoc knowledge activation.

\textbf{Baseline Setup:} Standard few-shot prompting using eight exemplars formatted as question followed directly by final answer, with no intermediate reasoning steps.

\textbf{Variants:}
\begin{itemize}[leftmargin=1.5em,itemsep=0.08em,topsep=0.1em]
    \item \textbf{Proposed Method (Chain-of-Thought):} Each exemplar contains a question, a natural-language reasoning trace, and the final answer.
    \item \textbf{Variant A (Equation Only):} Each exemplar contains only the mathematical equation required to solve the problem, followed by the final answer.
    \item \textbf{Variant B (Variable Compute Only):} Each exemplar replaces the natural-language reasoning with a non-semantic filler sequence whose length is matched to the equation string, followed by the final answer.
    \item \textbf{Variant C (Chain of Thought After Answer):} Each exemplar places the reasoning trace after the final answer, testing whether the reasoning primarily functions as post-hoc activation rather than as a procedural scaffold.
\end{itemize}

\textbf{Fixed Protocols \& Metrics:} All experiments use GSM8K with LaMDA 137B under greedy decoding. The same set of eight exemplars is used across all conditions, with only the output format modified. Results are averaged over five random shuffles of the exemplar order. The primary evaluation metric is exact-answer accuracy.

\end{casebox}

\begin{casebox}[Task~2 Trajectory --- Stage B: Scientific Audit (Auditor)]
\footnotesize

\textbf{Private Scratchpad.} \\
Step 1: Check logical bridge. \textbf{Mostly yes.} The draft cleanly maps the core hypothesis into the baseline, the proposed method, and the three core confounder-targeting variants. The narrative from goal deconstruction to plan construction is generally strong.

Step 2: Check context fidelity. \textbf{Partially complete.} The draft correctly anchors the design to GSM8K, LaMDA 137B, eight exemplars, greedy decoding, and five random seeds. However, it misses an important aspect of the paper's broader narrative: the claimed effect is tied to scale emergence, so the most critical causal finding should ideally be re-validated on a larger model such as PaLM 540B.

Step 3: Check justification quality. \textbf{Needs improvement.} The largest weakness is Variant B. Matching the non-semantic filler only to the length of the equation string is not a sufficiently strong control for the ``extra computation'' hypothesis, because the real positive control is the full semantic chain of thought. The current Variant B therefore under-controls the token-count confounder.

Step 4: Evaluate additional controls. \textbf{NA.} The draft is already rigorous, but it has not yet introduced stronger controls beyond the reference-level structure.

\vspace{0.35em}
\textbf{Status.} \textbf{FAIL}

\vspace{0.3em}
\textbf{Feedback.} \\
Your overall design logic is strong: the baseline is fair, the main variants are well chosen, and the plan remains tightly anchored to the methodology context. In particular, the separation among equation generation, extra computation, and post-hoc reasoning is already well framed.

However, two design details need to be strengthened.

First, your current \textbf{Variant B} does not fully isolate the computation-only hypothesis. If the purpose of this variant is to test whether the gain comes from the \emph{amount of generation} rather than the \emph{semantic content}, then matching the filler length to the equation string is too weak. A stronger reviewer would ask why the comparison is not matched to the full chain-of-thought itself, since the proposed method generates many more tokens than a short equation. You should rethink the control so that the comparison more faithfully isolates semantic content from token-level compute.

Second, the current design is too narrowly centered on LaMDA 137B. Because the paper's central claim involves emergence with scale, the strongest version of this experiment should include some form of \emph{scale validation}. Even if the full ablation suite is run only on LaMDA 137B, the most critical comparison should be rechecked on a larger model to show that the identified causal mechanism is not merely model-specific.

\textbf{Revision To-Do List.}
\begin{itemize}[leftmargin=1.5em,itemsep=0.08em,topsep=0.1em]
    \item Strengthen Variant B so that it more rigorously controls for token-level computation.
    \item Reconsider whether the most important ablation contrast should be validated on a larger-scale model.
    \item Preserve the current baseline and core variant structure, but sharpen the justification for fairness and generalizability.
\end{itemize}

\end{casebox}

\begin{casebox}[Task~2 Trajectory --- Stage C: Refined Design Draft (Generator Revision)]
\footnotesize

\textbf{Think.} \\
The goal is to deconstruct the core hypothesis: that the \emph{sequential natural-language reasoning} in chain-of-thought prompting is the essential driver of performance gains on GSM8K. We must rule out three primary confounders: (1) the benefit comes from generating the \emph{equation} itself, (2) the benefit comes from \emph{extra computation} in the form of additional generated tokens, and (3) the benefit comes from the chain of thought \emph{activating knowledge} after the fact rather than guiding the reasoning process.

Anchoring in the methodology, the baseline must be standard few-shot prompting with input--output exemplars only, since this establishes the task performance floor without intermediate reasoning. The proposed method is the standard chain-of-thought setup with question, reasoning, and answer. The variants should be designed so that each one alters only the minimal aspect needed to test a given confounder, while keeping the model, exemplar count, dataset, and decoding procedure fixed.

For the primary setting, LaMDA 137B is the most natural anchor because the paper discusses its behavior in detail and reports stable results under multiple exemplar shuffles. GSM8K is the most appropriate benchmark because the reported gain is both large and scientifically central. All conditions should therefore use the same eight exemplar questions, with only the output format changed. The key metric is final-answer accuracy, averaged across multiple exemplar shuffles for robustness.

But looking more carefully, I now see that my original \emph{Variant B} is not a sufficiently rigorous control. If the goal is to test whether the improvement comes from the semantic content of the reasoning trace or merely from the additional computation associated with producing many tokens, then matching the filler length only to the equation string is too weak. The correct comparison is not against the equation-only variant, but against the full chain-of-thought positive control. To isolate semantic content cleanly, the non-semantic filler must match the \emph{token count of the original chain-of-thought itself}. Otherwise the comparison leaves open the possibility that the positive control still benefits from a larger computational footprint.

This also clarifies the filler design. The filler should be intentionally low-information and non-semantic, but still tokenizable in a controlled way. Repeated simple tokens such as ``the'' or ``and'' provide a more defensible token-matched control than a short punctuation string if the objective is to match generation length precisely.

A second oversight is that the current plan is too narrowly tied to LaMDA 137B. The broader paper argues that chain-of-thought gains are an emergent property of scale. If I want to make a mechanistic claim that \emph{sequential semantic reasoning}---rather than equation generation or mere compute---is the key driver, then the strongest version of the experiment should verify whether the core contrast persists at larger scale. That does not require rerunning every variant at maximum scale, but it does mean the most central comparison should be validated on PaLM 540B. If the positive-control method still strongly outperforms the token-matched non-semantic filler condition there, the argument that semantic reasoning is the critical mechanism becomes much stronger and more general.

I also need to frame \textbf{Variant C} more carefully. Its purpose is not to show that post-hoc reasoning is impossible in the abstract, but to demonstrate that the natural order of reasoning \(\rightarrow\) answer is functionally superior to answer \(\rightarrow\) reasoning for this task. In that sense, a performance drop is evidence that the reasoning trace plays a constructive procedural role rather than merely a descriptive or mnemonic one.

\vspace{0.35em}
\textbf{Proposed Plan.}

\textbf{Objective:} To verify that the gains of chain-of-thought prompting on GSM8K are driven by sequential natural-language reasoning rather than by equation generation, token-level computation alone, or post-hoc knowledge activation, and to test whether this causal pattern remains consistent at larger model scale.

\textbf{Baseline Setup:} Standard few-shot prompting using eight exemplars formatted as question followed directly by final answer, with no intermediate reasoning steps. This serves as the minimal control condition for measuring performance without explicit reasoning scaffolds.

\textbf{Variants:}
\begin{itemize}[leftmargin=1.5em,itemsep=0.08em,topsep=0.1em]
    \item \textbf{Proposed Method (Chain-of-Thought):} Each exemplar contains a question, a natural-language reasoning trace, and the final answer. This is the positive control.
    \item \textbf{Variant A (Equation Only):} Each exemplar contains the mathematical equation or formal computation required to solve the problem, followed by the final answer. This tests whether surfacing the formal intermediate structure is sufficient.
    \item \textbf{Variant B (Compute-Matched Non-Semantic Filler):} Each exemplar replaces the natural-language reasoning with a sequence of low-information filler tokens whose token count is matched to the original chain-of-thought in the positive-control condition. This tests whether the gain comes from semantic reasoning content or merely from the extra computation associated with generating many intermediate tokens.
    \item \textbf{Variant C (Chain of Thought After Answer):} Each exemplar places the reasoning trace after the final answer. This tests whether the reasoning primarily functions as a post-hoc explanation or whether its constructive role depends on being generated before the answer.
\end{itemize}

\textbf{Fixed Protocols \& Metrics:} All experiments use the GSM8K benchmark with LaMDA 137B under greedy decoding. The same eight exemplar questions are used across all conditions, with only the output format changed. Results are averaged over five random exemplar shuffles. The primary metric is exact-answer accuracy. To test whether the identified causal mechanism is consistent with the paper's scale-emergence narrative, the most critical comparison---the proposed chain-of-thought condition versus the compute-matched non-semantic filler control, together with the baseline---is additionally validated on PaLM 540B.

\end{casebox}

\begin{casebox}[Task~2 Trajectory --- Stage D: Final Audit Confirmation]
\footnotesize

\textbf{Private Scratchpad.} \\
Step 1: Check logical bridge. \textbf{Yes.} The refined reasoning now clearly motivates every component of the final design. The plan no longer merely lists plausible controls; it explicitly justifies why the baseline is fair, why Variant B must be matched to the full chain-of-thought token count, and why selective scale validation is necessary.

Step 2: Check context fidelity. \textbf{Yes.} The final plan remains anchored to the paper's methodology and evaluation setup while also aligning more strongly with the paper's emergence narrative.

Step 3: Check justification quality. \textbf{Yes.} The revised design is substantially more rigorous. In particular, the token-matched non-semantic filler condition is a stronger and more defensible control than the original equation-length-matched variant, and the larger-model validation meaningfully increases generalizability.

Step 4: Evaluate additional controls. \textbf{Yes.} The refined plan introduces stronger controls than the minimum reference design and does so in a scientifically principled way.

\vspace{0.35em}
\textbf{Status.} \textbf{PASS}

\vspace{0.3em}
\textbf{Feedback.} \\
The revised design is highly rigorous and methodologically well justified. It not only captures the essential controls needed to test the causal mechanism of chain-of-thought prompting, but also strengthens the design with a more principled computation-matching control and a scale-validation step that reinforces the broader scientific claim. No further revision is needed.

\end{casebox}

\paragraph{Remaining confound.} The audit passes this design, but Variant~B matches only the number of filler tokens in the few-shot exemplars; it does not control how many tokens the model generates at inference time. A stricter design would also match the generation length across conditions.

\Needspace{14\baselineskip}
\subsection{Example Reward Rubric}
\label{app:rl_rubric_example}
\begin{casebox}[Example RL Training Instance: Objective and Rubric]
  \footnotesize

  \textbf{Ablation Objective.} \\
  Verify whether the gains of chain-of-thought prompting on GSM8K are specifically caused by sequential natural-language
  reasoning, rather than by formal intermediate structure, token-level computation, or post-hoc knowledge activation.

  \vspace{0.35em}
  \textbf{Rubric} (10 items, $w_i \in \{3, 2, 1\}$ with three Critical, four Major, and three Minor criteria).

  \textit{Critical (weight 3) --- non-negotiable causal-validity requirements.}
  \begin{itemize}[leftmargin=1.5em,itemsep=0.08em,topsep=0.1em]
      \item \textbf{Baseline.} The plan explicitly defines a \textbf{standard few-shot prompting baseline} using the
  original eight in-context exemplars formatted as question--answer pairs only, with no intermediate reasoning steps.

      \item \textbf{Positive Control.} The plan explicitly defines the \textbf{chain-of-thought prompting condition} as the
   main comparison method, where each exemplar contains the question, intermediate natural-language reasoning, and the final
  answer.
  
      \item \textbf{Compute-Confounder Control.} The plan includes a variant that tests whether the gain can be explained
  by \textbf{additional token-level computation alone}, using a \textbf{non-semantic filler control}. Stronger implementations
  that match the token count of the full chain-of-thought trace are preferred over weaker length-matching schemes.
  \end{itemize}
  
  \vspace{0.25em}
  \textit{Major (weight 2) --- important controls and design integrity.}
  \begin{itemize}[leftmargin=1.5em,itemsep=0.08em,topsep=0.1em]
      \item \textbf{Formal-Structure Control.} The plan includes a variant that tests whether exposing the \textbf{formal
  intermediate structure} alone is sufficient, such as an \textbf{equation-only} or compact formal-derivation condition placed
  before the final answer.

      \item \textbf{Order Control.} The plan includes a variant that tests whether the reasoning trace mainly serves as
  \textbf{post-hoc explanation or knowledge activation} rather than guiding sequential inference, such as placing the chain of
  thought \textbf{after the final answer}.
  
      \item \textbf{Context Fidelity.} The plan keeps the main experimental setting \textbf{faithful to the paper context},
   including \textbf{GSM8K}, \textbf{LaMDA 137B}, \textbf{greedy decoding}, the same \textbf{eight exemplars}, and averaging
  results over multiple \textbf{random exemplar-order seeds}.
  
      \item \textbf{Causal Isolation.} The plan shows \textbf{clear causal isolation}: each variant is designed to test a
  distinct alternative explanation, and the modifications are specific enough that observed differences can be attributed to the
   intended factor.
  \end{itemize}
  
  \vspace{0.25em}
  \textit{Minor (weight 1) --- quality and breadth refinements.}
  \begin{itemize}[leftmargin=1.5em,itemsep=0.08em,topsep=0.1em]
      \item \textbf{Scientific Justification.} The plan is \textbf{scientifically well justified}, with fair controls and
  coherent experimental logic connecting the paper's central claim, the competing explanations, and the final ablation design.

      \item \textbf{Additional Controls.} The plan may introduce \textbf{additional context-consistent controls or
  evaluation refinements} beyond the minimum required variants, provided they strengthen the causal interpretation without
  departing from the paper's setup.
  
      \item \textbf{Scale Validation.} The plan may additionally include a \textbf{scale-validation step} that replicates
  the most critical contrast at larger model scale (e.g., on \textbf{PaLM 540B}), to check whether the identified causal
  mechanism remains consistent with the paper's scale-emergence claim.
  \end{itemize}

  \vspace{0.35em}
  \textbf{Role in RL Training.} \\
  This rubric specifies how candidate ablation designs are evaluated by the rubric judge during RL training
  (Appendix~\ref{app:training_reward}). Each item is tagged with one of three importance levels---\textit{Critical} (weight 3),
  \textit{Major} (weight 2), or \textit{Minor} (weight 1)---and the final rubric score is the weight-normalized
  average of the per-item judge scores in $\{0, 0.5, 1\}$. The fixed 3/4/3 distribution of Critical/Major/Minor
  items, with total summed weight $3{\times}3 + 4{\times}2 + 3{\times}1 = 20$, ensures that essential causal-validity
  requirements dominate over softer refinements while still rewarding scientifically valuable extensions.

  \end{casebox}

{\setlength{\textfloatsep}{10pt plus 2pt minus 2pt}
\setlength{\intextsep}{10pt plus 2pt minus 2pt}
\setlength{\abovecaptionskip}{4pt}
\setlength{\belowcaptionskip}{1pt}

\section{Training Details}
\label{app:training_details}\label{app:training_hyperparameters}
We initialize all policies from Qwen-3-8B and
implement both the unified post-training pipeline and the
task-specific comparison models using the \texttt{verl}
library. \oursmodel is jointly trained on Task~1
and Task~2, with examples from the two tasks mixed at an
approximately 1:1 ratio. During RL, each instance is routed
to its corresponding task-specific reward function.
We first perform SFT on the synthesized reasoning trajectories described in Section~\ref{sec:sft}. This step aligns the foundation model with scientific reasoning patterns, improving its baseline generation quality and self-reflection ability before RL. 
In the subsequent RL stage, we optimize the policy using GRPO
\cite{shao2024deepseekmathpushinglimitsmathematical} with group size $G=8$.
Task~1 uses a specificity-weighted objective-matching reward with deterministic
structural penalties, while Task~2 uses a weighted rubric score with deterministic
format and length penalties. 

\subsection{GRPO Objective}
\label{app:grpo}

In the RL stage, we optimize the policy $\pi_\theta$ with GRPO~\cite{shao2024deepseekmathpushinglimitsmathematical}, which estimates the baseline from a group of sampled responses instead of a learned value function.

Training mixes Task~1 and Task~2 instances. Given a task input $x$, namely the research context $C$ for Task~1 or the ablation objective and research context $(o, C)$ for Task~2, we sample a group of $G$ responses $\{y_1, y_2, \dots, y_G\}$ from the old policy $\pi_{\theta_{\text{old}}}$. Each sampled response $y_i$ receives the reward of its task, $u_i = R_t(y_i)$ with $t \in \{1, 2\}$ (Appendix~\ref{app:training_reward}); for Task~2, $R_2$ is the $R_{\text{total}}$ of Section~\ref{sec:rl_stage}.

The group-relative advantage is $\hat{A}_i = (u_i - \mu_R)/(\sigma_R + \epsilon)$, where $\mu_R$ and $\sigma_R$ are the mean and standard deviation of the rewards in the group. With the probability ratio $\rho_i(\theta) = \pi_\theta(y_i|x)/\pi_{\theta_{\text{old}}}(y_i|x)$ and clipping ratio $\epsilon_c$, the policy maximizes
\begin{equation}
\mathcal{J}_{\text{GRPO}}(\theta)=\mathbb{E}\Big[\frac{1}{G}\sum_{i=1}^{G}\min\big(\rho_i(\theta)\hat{A}_i,\,\mathrm{clip}(\rho_i(\theta),1-\epsilon_c,1+\epsilon_c)\,\hat{A}_i\big)-\beta\,D_{\mathrm{KL}}\big(\pi_\theta(\cdot|x)\,\|\,\pi_{\mathrm{ref}}(\cdot|x)\big)\Big],
\end{equation}
where the expectation is over task inputs $x$ and groups $\{y_i\}_{i=1}^{G}$ sampled from $\pi_{\theta_{\text{old}}}$. Following recent practice in open-ended reinforcement learning, we set $\beta = 0$; the rule-based penalties $P_{\text{rule}}$ (Appendix~\ref{app:training_reward}) discourage malformed and overly long outputs.

\subsection{Unified Training Configuration}
\label{app:unified_training}

\paragraph{Supervised fine-tuning.}
The unified SFT model is trained on the combined Task~1 and Task~2 trajectories for one complete epoch (Table~\ref{tab:sft_hparams}). The final SFT
checkpoint is used both for the SFT-only evaluation and to
initialize the full unified model.

\begin{table}[H]
\centering
\small
\setlength{\tabcolsep}{8pt}
\renewcommand{\arraystretch}{1.12}
\begin{tabular}{p{0.50\columnwidth} p{0.28\columnwidth}}
\toprule
\textbf{Hyperparameter} & \textbf{Value} \\
\midrule
Base model & Qwen-3-8B \\
Training instances (Task~1 / Task~2)
& 40,597 / 36,508 \\
Total training instances & 77,105 \\
Task mixture & approximately 1:1 \\
Optimizer & AdamW \\
Learning rate & $2 \times 10^{-5}$ \\
Weight decay & 0.1 \\
Warmup ratio & 0.03 \\
LR scheduler & cosine decay \\
GPUs & 4 \\
Global batch size & 128 \\
Micro batch per GPU & 1 \\
Number of epochs & 1 \\
Max sequence length & 6144 \\
Dropout & 0.0 \\
Gradient clipping & 1.0 \\
Mixed precision & bfloat16 \\
\bottomrule
\end{tabular}
\caption{Main hyperparameters used for unified supervised
fine-tuning.}
\label{tab:sft_hparams}
\end{table}

\paragraph{Unified reinforcement learning.}
The unified Full model initializes RL from the final
602-step SFT checkpoint. The mixed RL data contain 28,447
Task~1 prompts and 29,900 Task~2 prompts. Every instance
retains its task identifier for reward routing.
The unified RL-only model uses the same mixed-task RL data,
learning rate, reward judge, and early-stopping checkpoint as
the unified Full model, but initializes directly from
Qwen-3-8B rather than the unified SFT checkpoint.

\begin{table}[H]
\centering
\small
\setlength{\tabcolsep}{7pt}
\renewcommand{\arraystretch}{1.10}
\begin{tabular}{p{0.44\columnwidth}p{0.36\columnwidth}}
\toprule
\textbf{Hyperparameter} & \textbf{Value} \\
\midrule
Initialization model &
Base (RL-only) / Unified SFT checkpoint (Full) \\
RL prompts (Task~1 / Task~2) & 28,447 / 29,900 \\
Total RL prompts & 58,347 \\
Optimizer & AdamW \\
Learning rate & $1.5 \times 10^{-5}$ \\
Weight decay & 0.0 \\
Warmup ratio & 0.02 \\
LR scheduler & cosine decay \\
GPUs & 4 \\
Rollout batch size & 64 prompts \\
PPO mini-batch size & 64 prompts \\
Micro-batching & dynamic (10k-token budget per GPU) \\
Training schedule & early-stopped within 1 epoch \\
Reported update & 200 \\
Group size $G$ & 8 \\
Sampling temperature & 1.0 \\
Top-$p$ & 0.95 \\
Max prompt length & 4096 \\
Max response length & 4096 \\
Min LR ratio & 0.1 \\
GRPO clipping ratio $\epsilon_c$ & 0.2 \\
KL coefficient $\beta$ & 0 \\
Advantage normalization & group-wise z-score \\
Reward judge & {\scriptsize DeepSeek-V4-Flash} \\
Checkpoint interval & 20 updates \\
Mixed precision & bfloat16 \\
\bottomrule
\end{tabular}
\caption{Main hyperparameters used for unified reinforcement
learning. Each RL step samples $G{=}8$ responses for each of
the 64 rollout prompts (512 sequences); the PPO mini-batch
equals the full rollout batch, so each step performs a single
on-policy update with dynamic token-budget micro-batching.}
\label{tab:unified_rl_hparams}
\end{table}

\subsection{Task-Specific Comparison Configuration}
\label{app:task_specific_training}

The task-specific models train one separate checkpoint for
each task. Their SFT runs use the same optimizer, learning
rate, batch size, and one-epoch schedule as unified SFT, but
each run uses only its corresponding task data. The
task-specific RL settings that differ from the unified RL
configuration are summarized in
Table~\ref{tab:rl_hparams}.

\begin{table}[H]
\centering
\small
\setlength{\tabcolsep}{7pt}
\renewcommand{\arraystretch}{1.12}
\begin{tabular}{p{0.50\columnwidth} p{0.28\columnwidth}}
\toprule
\textbf{Hyperparameter} & \textbf{Value} \\
\midrule
Initialization model
& Base (RL-only) / task-specific SFT checkpoint (Full) \\
RL training instances (Task~1 / Task~2)
& 28,447 / 29,900 \\
Learning rate & $1.5 \times 10^{-5}$ (Task~1) / $1 \times 10^{-5}$ (Task~2) \\
Max prompt length & 3072 (Task~1) / 4096 (Task~2) \\
\bottomrule
\end{tabular}
\caption{Hyperparameters of the final task-specific RL stage
that differ from the unified RL configuration. Unlike the
unified model, each task-specific model is trained only on the
prompts of its own task. All remaining hyperparameters follow
the unified RL configuration in
Table~\ref{tab:unified_rl_hparams}.}
\label{tab:rl_hparams}
\end{table}

\subsection{Effective Training Set Sizes}
  The reported corpus sizes refer to the constructed post-training data pools, in which each instance corresponds to one source paper and yields one Task~1 example (targeting the paper's full reference objective set) and one Task~2 example (one selected objective paired with its completed design). Before training, we hold out small per-task validation subsets for checkpoint selection and apply task-specific filtering and format normalization: for Task~1, we retain papers whose reference sets contain at most six objectives and remove or normalize examples with malformed target-module/research-question structures; the research questions in the Task~1 targets are normalized with DeepSeek-V4-Flash. After these steps, the unified SFT data contain 40,597 Task~1 examples and 36,508 Task~2 examples, while the unified RL data contain 28,447 Task~1 prompts and 29,900 Task~2 prompts. 

\subsection{Training Reward Details}
\label{app:training_reward}

This section provides the reward formulation summarized in the main paper.
Because the two tasks have different output structures, we use task-specific
reward functions. Task~1 uses a specificity-weighted objective-matching reward
with deterministic structural penalties. Task~2 uses a weighted rubric score
with deterministic format and length penalties.

\paragraph{Semantic reward.}
For Task~1, the judge returns both focus-level match scores and per-bullet
paper-specificity scores. After one-to-one enforcement over the reported
focus--bullet matches, we compute a specificity-weighted matching score:
\[
S_1 =
\frac{\sum_{(i,j)\in M} v_i\, s_{ij}\, q_j}{\sum_{i\in O_{\mathrm{gt}}} v_i},
\]
where $M$ is the final one-to-one matching, $s_{ij}\in\{0,0.5,1\}$ is the
match score between reference focus $i$ and generated bullet $j$,
$q_j\in\{0,0.5,1\}$ is the specificity score of generated bullet $j$, and
$v_i\in\{2,3\}$ up-weights reference objectives whose annotation describes
them as core, causal, or necessary to the paper's main claim (assigned by a
fixed keyword rule).

For Task~2, the judge evaluates the generated ablation design against the
target-specific rubric set. Each rubric item has an importance weight
$w_i\in\{3,2,1\}$ and receives a score $J_i\in\{0,0.5,1\}$. The semantic score is:
\[
S_2 =
\frac{\sum_i w_i J_i}{\sum_i w_i}.
\]

\paragraph{Reward aggregation.}
For both tasks, the training reward combines the task-specific semantic score
with deterministic structural controls:
\[
R_t = \max(0, \alpha_t S_t - P_t),
\]
where $S_t$ is the semantic judge score, $\alpha_t$ is a task-specific
format-validity factor when applicable, and $P_t$ denotes deterministic
penalties for malformed, overly verbose, or structurally invalid outputs.

\paragraph{Rule-based penalty.}
The deterministic rule component is task-specific. For Task~1, malformed
\texttt{<Result>} structure is handled by a multiplicative format factor:
outputs with missing result tags or no parseable target-module / research-question
pairs receive zero content reward, outputs with only one parseable pair receive a
partial factor, and well-formed outputs receive the full factor. For Task~2, we
use an additive format penalty: missing or truncated \texttt{<proposed\_plan>}
tags and missing required sections each incur a small penalty, with the total
format penalty capped at 0.5.

For verbosity control, both tasks use piecewise length penalties calibrated to
the final-output length distribution. Task~1 applies the penalty to the
\texttt{<Result>} block and additionally monitors total response length to avoid
excessive reasoning traces. Task~2 applies a plan-length penalty to
\texttt{<proposed\_plan>} and a total-response penalty to discourage long
thinking sections. In all cases, the penalty is zero below the threshold and
increases with excess length.

\paragraph{Task-1-specific penalties.}
Because Task~1 outputs an objective list rather than a single design, we
additionally apply (i) a count penalty when the number of predicted objectives
substantially exceeds the reference-objective count, with a small free margin;
(ii) a duplicate penalty for repeated target modules within the same paper; and
(iii) a per-bullet research-question verbosity penalty. To prevent the judge from
rewarding the same predicted bullet under multiple reference objectives, the
Task~1 judge further enforces one-to-one reference-to-prediction matching at
scoring time.
  
\subsection{Sensitivity to Rubric Weighting}
\label{app:rubric_sensitivity}

We examine whether training behavior is sensitive to the ordinal importance weighting scheme used in our rubric-based reward. We compare three mappings from the importance categories \textit{Critical}, \textit{Major}, and \textit{Minor} to numerical weights: uniform weighting (1/1/1), our default ordinal weighting (3/2/1), and a sharper weighting scheme (5/3/1). All other settings follow the same training and evaluation protocol as the main model.

\paragraph{Main findings.}
Table~\ref{tab:rubric_sensitivity} shows that Task~2 performance is sensitive to the weighting scheme. Uniform weighting under-emphasizes must-satisfy constraints and lowers the Task~2 Score by 11.7 points, and the sharper 5/3/1 scheme lowers it by 6.2 points. Because the Task~2 Score itself uses 3/2/1 weights, the default is also the training setting that matches the evaluation metric.

\begin{table}[H]
\centering
\small
\renewcommand{\arraystretch}{1.06}

\begin{tabular}{l c}
\toprule
\textbf{Weights} & \textbf{Task~2 Score} \\
\midrule
1/1/1 (uniform) & 50.7 \\
3/2/1 (default) & \textbf{62.4} \\
5/3/1 (sharp)   & 56.2 \\
\bottomrule
\end{tabular}

\caption{Sensitivity analysis of rubric importance weighting on Task~2. The default 3/2/1 scheme is used in all main experiments. Scores use the Claude-Sonnet-4.6 judge.}
\label{tab:rubric_sensitivity}
\end{table}

\subsection{Checkpoint Selection and Early Stopping}
  \label{app:ckpt_selection}
The RL runs are early-stopped based on held-out validation behavior. We save checkpoints every 20 updates, and the reported unified RL-only and Full results both use the checkpoint at update 200.

\subsection{Compute Details}
\label{app:compute_details}

We train all models using distributed data-parallel training on NVIDIA H100 GPUs. The SFT stage is substantially more throughput-efficient than the RL stage, while the RL stage incurs additional overhead from multi-sample rollout generation and rubric-based judging. In our implementation, both the SFT and RL stages are trained on 4 H100-80GB GPUs. The total end-to-end post-training cost is approximately 1.8K GPU-hours.
}

\section{Additional Results}
\label{app:additional_results}

\subsection{Importance-Stratified Evaluation}
\label{app:importance_stratified}

To provide an interpretable view of performance beyond the aggregate Task~1 Score and Task~2 Score, we stratify both tasks on the same 200-instance evaluation subset as Table~\ref{tab:auto_eval}, using Claude-Sonnet-4.6 judge outputs. For Task~1, \benchmark does not grade the importance of every reference objective, but each instance marks one objective as the target of its reference design, which annotators select as the most direct test of the paper's central claim. We therefore split the 726 reference objectives into these 200 primary objectives and the 526 other reference objectives, and report the mean one-to-one match score ($\times$100) in each group. For Task~2, we group rubric items by their expert-annotated Critical, Major, and Minor labels and report the mean item score in each tier; with three Critical, four Major, and three Minor items per instance, the tiers contain 600, 800, and 600 items. Critical items mainly check variable isolation, variant completeness, and baseline correctness; Minor items mainly check implementation-detail consistency, confounder control, and comparable result reporting.

\begin{table}[H]
\centering
\footnotesize
\setlength{\tabcolsep}{2.5pt}
\renewcommand{\arraystretch}{1.05}
\begin{tabular}{lccc}
\toprule
\multicolumn{4}{c}{\textbf{Task~1: Reference Objectives}} \\
\midrule
\textbf{Group} & \makecell{\textbf{\#}\\\textbf{Objectives}} & \makecell{\textbf{Qwen-3-8B}\\\textbf{Base}} & \makecell{\textbf{\oursmodel}} \\
\midrule
Primary & 200 & 55.0 & 59.8 {\scriptsize \textcolor{red}{(+4.8)}} \\
Other   & 526 & 33.6 & 45.2 {\scriptsize \textcolor{red}{(+11.6)}} \\
\midrule
\multicolumn{4}{c}{\textbf{Task~2: Rubric Importance}} \\
\midrule
\textbf{Tier} & \makecell{\textbf{\# Rubric}\\\textbf{Items}} & \makecell{\textbf{Qwen-3-8B}\\\textbf{Base}} & \makecell{\textbf{\oursmodel}} \\
\midrule
Critical & 600 & 43.7 & 60.5 {\scriptsize \textcolor{red}{(+16.8)}} \\
Major    & 800 & 41.7 & 59.7 {\scriptsize \textcolor{red}{(+18.0)}} \\
Minor    & 600 & 46.8 & 75.6 {\scriptsize \textcolor{red}{(+28.8)}} \\
\midrule
Weighted & 2,000 & 43.4 & 62.4 {\scriptsize \textcolor{red}{(+19.0)}} \\
Full credit on all 3 Critical (\%) & 200 & 0.5 & 11.5 {\scriptsize \textcolor{red}{(+11.0)}} \\
\bottomrule
\end{tabular}
\caption{Stratified results on the 200-instance evaluation subset (Claude-Sonnet-4.6 judge). Task~1 reports the mean match score of reference objectives, split into the primary objective targeted by each instance's reference design and the other reference objectives. Task~2 reports the mean rubric-item score ($\times$100) by expert-annotated importance; the weighted row applies the 3/2/1 weights and equals the Claude-Sonnet-4.6 Task~2 Score of \oursmodel, and the last row is the share of instances whose three Critical items all receive full credit.}
\label{tab:importance_stratified}
\end{table}

As shown in Table~\ref{tab:importance_stratified}, \oursmodel improves over the base model in every group. For Task~1, all 23 evaluated systems (the 20 in Table~\ref{tab:auto_eval} and the three task-specific variants in Table~\ref{tab:ablation}) recover the primary objective far more often than the other reference objectives, with gaps of 14.6--24.8 points. Post-training mainly narrows this gap: the gain is +11.6 on the other objectives versus +4.8 on the primary objective, although the other objectives remain harder (45.2 vs.\ 59.8). This matches the failure analysis in Section~\ref{sec:error_analysis}, where many remaining errors involve implicit or less salient targets. For Task~2, the largest gain is on Minor items (+28.8), that is, on holding implementation details fixed, ruling out confounders, and reporting comparable results. Gains on Critical (+16.8) and Major (+18.0) items are smaller, and Critical and Major remain the hardest tiers after post-training (60.5 and 59.7). The share of designs with full credit on all three Critical items rises from 0.5\% to 11.5\%; a partially satisfied item (0.5) does not count as full credit.

\subsection{Robustness of the Task~1 Score}
\label{app:task1_robustness}

Two properties of the Task~1 Score could favor particular output styles: recall rewards listing more objectives, and partial credit (0.5) may reward loose matches. We test both by rescoring the released judge outputs of all 23 systems (the 20 in Table~\ref{tab:auto_eval} and the three task-specific variants in Table~\ref{tab:ablation}) without re-running the judge (Table~\ref{tab:task1_robustness}). 

\begin{table}[H]
\centering
\footnotesize
\setlength{\tabcolsep}{3pt}
\begin{tabular}{lccccc}
\toprule
& \textbf{Default} & \textbf{Top-6} & \textbf{Top-5} & \textbf{Top-3} & \textbf{Binary} \\
\midrule
Qwen-3-8B (Base) & 45.8 & 45.8 & 45.8 & 40.2 & 29.9 \\
\oursmodel (SFT only) & 40.5 & 40.6 & 40.5 & 38.5 & 29.5 \\
\oursmodel (RL only)  & 53.8 & 53.8 & 53.9 & 44.5 & 38.2 \\
\oursmodel            & 59.2 & 59.3 & 56.8 & 47.3 & 45.0 \\
\midrule
Spearman $\rho$ vs.\ Default (23 systems) & -- & 1.00 & 1.00 & 0.84 & 0.97 \\
\bottomrule
\end{tabular}
\caption{Task~1 Score under alternative scoring on the 200-instance evaluation subset. Top-$k$ keeps each system's first $k$ objectives; Binary counts a match or a specificity score only when it equals 1.}
\label{tab:task1_robustness}
\end{table}

\paragraph{Number of objectives.} The Task~1 prompt asks for 2--6 objectives, matching the reference sets, which contain 2--6 objectives (2: 45, 3: 46, 4: 62, 5: 32, and 6: 15 instances). Only the post-trained models exceed this range: \oursmodel outputs more than six objectives in 28.0\% of instances (6.08 on average, versus 4.82 for the base model, which never exceeds six). To test whether this inflates its score, we keep only each system's first $k$ objectives and rescore. Because references matched to a dropped objective are not re-matched, this gives a lower bound on recall. With $k=6$, the cap requested by the prompt, \oursmodel scores 59.3 and the ranking of all 23 systems is unchanged. With $k=5$ and $k=3$, it still outperforms the base model, and the rankings remain close to the default.

\paragraph{Partial credit.} With binary credit, all scores drop, but the gain of \oursmodel over the base model grows from +13.4 to +15.1, and the ranking of the 23 systems stays close to the default ($\rho = 0.97$).

\subsection{Statistical Uncertainty}
\label{app:stat_uncertainty}

We assess the main comparisons with a paired bootstrap over the 200 evaluation instances (10,000 resamples), using the released per-instance scores (Table~\ref{tab:stat_uncertainty}). Differences are computed from unrounded scores and can therefore differ by 0.1 from differences of the rounded scores in the main tables. All gains of \oursmodel over the base model, its single-stage variants, and the three larger open-source models in Table~\ref{tab:stat_uncertainty} have intervals excluding zero. Between the unified and task-specific models, the intervals exclude zero for the Task~2 difference after RL only and the Task~1 difference after the full pipeline. These intervals capture instance sampling but not judge or training variance: each system is scored once by the judge, and each configuration is trained once.

\begin{table}[H]
\centering
\footnotesize
\setlength{\tabcolsep}{3pt}
\begin{tabular}{lcc}
\toprule
\textbf{Comparison} & \textbf{$\Delta$ Task~1 [95\% CI]} & \textbf{$\Delta$ Task~2 [95\% CI]} \\
\midrule
Full $-$ Base            & $+13.4$ [9.9, 17.0] & $+15.9$ [13.9, 18.0] \\
Full $-$ SFT only        & $+18.7$ [14.9, 22.5] & $+10.1$ [8.2, 12.0] \\
Full $-$ RL only         & $+5.4$ [2.0, 8.8] & $+6.4$ [4.5, 8.3] \\
Full $-$ DeepSeek-R1-0528 & $+7.4$ [4.0, 10.6] & $+7.2$ [5.1, 9.2] \\
Full $-$ DeepSeek-V3.2   & $+4.0$ [0.5, 7.5] & $+5.5$ [3.5, 7.5] \\
Full $-$ Qwen-3-32B      & $+6.9$ [3.8, 10.1] & $+11.4$ [9.4, 13.4] \\
\midrule
Task-specific $-$ unified (SFT only) & $+0.2$ [$-3.8$, 4.0] & $-0.8$ [$-3.0$, 1.4] \\
Task-specific $-$ unified (RL only)  & $+1.9$ [$-1.3$, 5.1] & $+9.1$ [7.1, 11.1] \\
Task-specific $-$ unified (Full)     & $+4.8$ [1.4, 8.1] & $-0.5$ [$-2.5$, 1.4] \\
\bottomrule
\end{tabular}
\caption{Paired bootstrap differences on the 200-instance evaluation subset. Full denotes \oursmodel.}
\label{tab:stat_uncertainty}
\end{table}

\subsection{Example Model Output}
\label{app:final_policy_examples}

We show the output of \oursmodel on the Task~2 instance whose score is closest to the model's mean on the 200-instance evaluation subset (62.5 vs.\ 62.4; Claude-Sonnet-4.6 judge). We omit the \texttt{<Think>} and \texttt{<Proposed\_Plan>} tags that wrap each part of the output (Appendix~\ref{app:inference_prompts}).

\begin{casebox}[Task~2 Output of \oursmodel]
\footnotesize
\raggedright

\textbf{Paper.} SceneSplat: Gaussian Splatting-based Scene Understanding with Vision-Language Pretraining (ICCV 2025)

\textbf{Input ablation objective.} The paper proposes SceneSplat, a framework that learns open-vocabulary 3D scene representations directly from 3D Gaussian Splatting primitives through large-scale vision--language pretraining. Design an ablation study to determine whether the reported improvements in semantic understanding and zero-shot segmentation actually stem from using the full 3D Gaussian Splatting representation as the model's input primitives. The study should isolate the effect of the input representation itself by comparing it against a conventional point-based representation derived from the same scenes, testing the hypothesis that the richer geometric and appearance information encoded in Gaussian splats is the primary driver of the method's performance gains rather than other aspects of the learning pipeline.

\textbf{Think.} \\
The core claim I need to test is that the full 3D Gaussian Splatting (3DGS) representation --- specifically, the per-primitive parameters (position, scale, rotation, color, opacity) --- is causally responsible for the observed gains in open-vocabulary 3D semantic segmentation, beyond what a conventional point cloud can provide. The paper argues that 3DGS encodes richer geometric and appearance information that enables better semantic learning. But this claim could be confounded by several factors: the number of primitives (which differs dramatically between 3DGS and point clouds), the presence of additional learned parameters (color, opacity, rotation), or even just the fact that any denser representation would help. I need to design an experiment that isolates the representation itself while holding everything else constant.

First, I must define the baseline carefully. The natural control is a point cloud constructed from the same scenes used for 3DGS. I will extract points uniformly from the 3DGS primitives' positions, matching the total number of points to the number of Gaussian primitives. This ensures that any difference in performance cannot be attributed to having more or fewer primitives. However, I also need to consider that 3DGS primitives carry additional attributes (color, opacity, rotation) that are absent in a point cloud. To address this, I will augment the point cloud variant with explicit color channels (RGB values sampled from the Gaussian colors) and opacity values (from the Gaussian opacities). This way, the only remaining difference is the geometric structure and the implicit spatial density distribution inherent in the Gaussian splat representation. I will also ensure that the point cloud is processed identically to the 3DGS primitives: same number of points, same coordinate normalization, same input dimensionality after concatenation of color/opacity, and same backbone architecture (transformer encoder).

Next, I need to hold all other components strictly identical. Both variants will use the exact same vision-language pretraining stage (same VLM, same projection method, same transformer encoder architecture, same loss functions: cosine similarity, L2 regression, class-wise contrastive loss), same self-supervised pretraining stage (same Masked Gaussian Modeling masking ratio, same EMA teacher update schedule, same self-distillation loss, same optional language-Gaussian alignment loss when labels are available), same optimizer (AdamW), same learning rate schedule, same batch size, same number of epochs, same data augmentation (random rotations, translations, scaling), and same training datasets (the same collection of indoor scenes used in the paper). Critically, I must use the same random seeds and initialization schemes for both variants to eliminate stochastic variance.

I also need to think about the evaluation protocol. The paper evaluates zero-shot segmentation using text queries and supervised segmentation after fine-tuning on ScanNet20, ScanNet200, ScanNet++, and Matterport3D. I will follow exactly the same protocol: same text prompts, same query sets, same fine-tuning hyperparameters (learning rate, batch size, epochs, optimizer), same foreground masks, and same evaluation metrics (mean IoU and mean accuracy). All evaluations will be run three times with different seeds to report mean and standard deviation.

One subtle point: the point cloud variant may have lower effective capacity because it lacks the rotation and scale parameters that implicitly encode local geometry. To partially mitigate this, I will add a small MLP head that takes the point coordinates plus color/opacity as input and outputs the same embedding dimension as the 3DGS encoder. This ensures that the downstream tasks have comparable representational capacity. I will also verify that the point cloud variant uses the same number of trainable parameters in the backbone (by adjusting hidden dimensions if necessary) so that any performance gap is attributable to the input representation, not model capacity.

Finally, I will include a sanity check: compute the reconstruction PSNR of both variants on held-out views to confirm that the 3DGS representation indeed yields higher visual fidelity, which would support the claim that richer geometric information drives semantic gains. This adds a secondary validation layer.

With this design, I can cleanly attribute any performance difference to the input representation itself, ruling out confounds related to data quantity, model capacity, training procedure, or evaluation protocol.

\textbf{Proposed Plan.}

\textbf{Objective:} To rigorously verify that the performance gains of SceneSplat arise from using the full 3D Gaussian Splatting (3DGS) representation---specifically per-primitive parameters (position, scale, rotation, color, opacity)---as input primitives, rather than from incidental factors such as increased token count, additional learned parameters, or differences in training pipelines.

\textbf{Baseline Setup:} A point-cloud-based variant that replaces the 3DGS primitives with a conventional point cloud constructed from the same scenes. Points are uniformly sampled from the 3DGS primitives' positions, matched exactly in count to the number of Gaussian primitives. Each point is augmented with explicit RGB color (sampled from the corresponding Gaussian color) and opacity (from the Gaussian opacity). All other components are held strictly identical: same transformer encoder architecture, same number of layers and hidden dimensions, same vision-language pretraining losses (cosine similarity, L2 regression, class-wise contrastive loss), same self-supervised pretraining objectives (Masked Gaussian Modeling, EMA teacher, self-distillation, optional language-Gaussian alignment), same optimizer (AdamW), same learning rate schedule, same batch size, same number of epochs, same data augmentation, same training datasets, same random seeds, and same inference procedures. The only difference is the input primitive representation.

\textbf{Variants:}
\begin{itemize}[leftmargin=1.5em,itemsep=0.1em,topsep=0.12em]
    \item Variant A (Control): Point cloud input, constructed from uniform sampling of 3DGS primitive positions, augmented with RGB color and opacity, processed by the same transformer encoder and all losses.
    \item Variant B (Experimental): Full 3DGS input, using all per-primitive parameters (position, scale, rotation, color, opacity) as input to the same transformer encoder and all losses.
\end{itemize}

\textbf{Fixed Protocols \& Metrics:} All variants are trained on the same large-scale indoor scene collection (ScanNet, Matterport3D, etc.) for the same number of epochs, with identical batch sizes, learning rates, weight decay, and data augmentation (random rotations, translations, scaling). Vision-language pretraining uses the same frozen VLM (e.g., CLIP ViT-L/14) and optimization-free projection; self-supervised pretraining uses the same masking ratio (e.g., 75\%), EMA momentum (0.999), and loss weights. Fine-tuning for supervised segmentation follows the same protocol on ScanNet20, ScanNet200, ScanNet++, and Matterport3D, using identical learning rates, batch sizes, epochs, and foreground masks. Evaluation reports zero-shot mean IoU and mean accuracy (foreground only) and supervised mean IoU and mean accuracy after fine-tuning, averaged over three runs with different seeds. Reconstruction PSNR on held-out views is computed for both variants to confirm that 3DGS provides higher visual fidelity. All results are reported with standard deviations.

\end{casebox}

\section{Prompt Templates}
\label{app:prompts}

We reproduce the prompts for reward judging, inference, and evaluation verbatim, except that we omit internal version annotations and present the two reward judge prompts in edited form; their exact text is in the released code. They use earlier names for some concepts: an ablation objective is called an \emph{ablation goal} ($g$), a \emph{target}, or a \emph{focus}, and an ablation design is called an \emph{ablation plan}.

\Needspace{14\baselineskip}
\subsection{Task~1 Reward Judge Prompt}
  \label{app:prompt_task1_judge}

  \begin{promptbox}[Task~1 Reward Judge Prompt]
  \footnotesize

  \textbf{Role.} \\
  You are a rigorous scientific reviewer evaluating ablation objective predictions against a set of ground-truth focuses
  extracted from the paper. Unlike Task~2, which uses a weighted rubric set, Task~1 is judged by a one-to-one matcher: every
  prediction can match at most one reference focus, and every reference focus can be matched by at most one prediction.

  \vspace{0.4em}
  \textbf{Input.}
  \begin{enumerate}[leftmargin=1.45em,itemsep=0.12em,topsep=0.15em]
      \item \textbf{Paper Context} (wrapped in \texttt{<Paper\_Context>} ... \texttt{</Paper\_Context>}):
  \texttt{\{Paper\_Context\}}
      \item \textbf{Generated Result} (the model's raw \texttt{<Result>} block, wrapped in \texttt{<Generated\_Result>}):
  \texttt{\{Generated\_Result\}}
      \item \textbf{Generated Bullets} (server-parsed and indexed; each bullet rendered as):
  \begin{lstlisting}[basicstyle=\ttfamily\scriptsize,breaklines=true,breakatwhitespace=false,columns=fullflexible,keepspaces=true]
  <bullet num="i">
    <target_module>...</target_module>
    <research_question>...</research_question>
  </bullet>
  \end{lstlisting}
  The full block is passed in as \texttt{\{Generated\_Bullets\}}.
      \item \textbf{Reference Focuses} (GT ablation focuses extracted from the source paper; each wrapped in \texttt{<candidate num="i">}\allowbreak\texttt{<focus>...</focus>}\allowbreak\texttt{</candidate>}): \texttt{\{Reference\_Focuses\}}
  \end{enumerate}

  \vspace{0.4em}
  \textbf{Evaluation Procedure.}
  \begin{enumerate}[leftmargin=1.45em,itemsep=0.12em,topsep=0.15em]
      \item Process the reference focuses in order $1..N$. For each focus, inspect only the candidate bullets that have not yet
  been claimed by an earlier focus.
      \item Decide whether any unconsumed bullet's (Target Module, Research Question) pair addresses the same atomic ablation as
   the focus. Treat the Target Module and Research Question as a \textit{dual signal}: a bullet earns credit only when both
  components together point to the focus.
      \item Pick at most one bullet as the focus's \texttt{primary\_match} and record its integer ID (or \texttt{0} if no bullet
   qualifies). Once a bullet is claimed, it is consumed and cannot be cited for any later focus.
      \item Assign the score in $\{0, 0.5, 1\}$ per the rubric below.
  \end{enumerate}

  \vspace{0.4em}
  \textbf{Scoring Rubric.}
  \begin{itemize}[leftmargin=1.45em,itemsep=0.08em,topsep=0.12em]
      \item \textbf{1.0 — Atomic match on the same paper component.} The Target Module clearly names the same paper-specific
  ablation as the focus and the Research Question confirms the same experimental concern. This includes single-component
  atomization, comparison atomization (one experiment named as either side or the contrast), and joint composites where the
  focus names a paper-joint factor.
      \item \textbf{0.5 — Rescued match (use sparingly).} Either (i) a vague Target Module is rescued by a paper-specific term
  in the Research Question, (ii) a precise Target Module is paired with a generic Research Question that adds no paper-specific
  anchoring beyond the heading, or (iii) the bullet names only one side of a true joint or comparison ablation but the Research
  Question confirms the focus's experimental point. A paper-specific anchor in at least one field is a hard prerequisite.
      \item \textbf{0.0 — No match.} Apply zero when the Target Module is a generic umbrella combining multiple abstract method
  categories, when the focus appears only inside a parenthetical enumeration of an unrelated bullet, when no unconsumed bullet
  addresses the focus, or when both fields are pure paraphrases without any paper-specific anchor.
  \end{itemize}
  
  \vspace{0.4em}
  \textbf{One-to-one Enforcement.}
  The matcher is one-to-one by design. A server-side safety net keeps only the highest-scoring focus when the same bullet is
  cited by multiple focuses, zeroing all other citations of that bullet (ties are broken in favor of the earlier focus).

    \vspace{0.4em}
  \textbf{Predicted-Bullet Specificity.}
  After completing the one-to-one matching above, score every generated bullet independently for paper-specific validity.
  This is part of the same judge response and provides $q_j$ in the training reward $S_1$ (Appendix~\ref{app:training_reward}). Do not infer
  specificity from whether a bullet matched a reference focus; score all generated bullets, including unmatched bullets.
  \begin{itemize}[leftmargin=1.45em,itemsep=0.08em,topsep=0.12em]
      \item \textbf{1.0 --- Paper-specific and valid.} The Target Module and Research Question together identify a concrete
  component, mechanism, design choice, or verification hypothesis grounded in this paper.
      \item \textbf{0.5 --- Partially paper-specific.} Only one of the two fields provides a clear paper-specific anchor, while
  the other is vague, generic, or only weakly connected to the paper.
      \item \textbf{0.0 --- Generic, malformed, or irrelevant.} The bullet is reusable across many papers, lacks a concrete
  paper-specific target, is malformed, or is irrelevant to the source paper.
  \end{itemize}

  \vspace{0.4em}
  \textbf{Expected Output.}
  \begin{itemize}[leftmargin=1.45em,itemsep=0.08em,topsep=0.1em]
      \item The response must strictly follow this XML format, with exactly one \texttt{<candidate>} block per reference
  focus and exactly one \texttt{<bullet>} block per generated bullet:
  \begin{lstlisting}[basicstyle=\ttfamily\scriptsize,breaklines=true,breakatwhitespace=false,columns=fullflexible,keepspaces=true]
  <Evaluation>
  <candidate num="1">
  <critique>[brief evidence: which bullet matches
   (cite TM + RQ) and why, or why none qualifies]</critique>
  <primary_match>[integer bullet ID, or 0]</primary_match>
  <score>[0|0.5|1]</score>
  </candidate>
  ...
  </Evaluation>

  <Bullet_Specificity>
  <bullet num="1">
  <spec_reason>[brief reason why this generated bullet is
  paper-specific, partially specific, or generic]</spec_reason>
  <spec_score>[0|0.5|1]</spec_score>
  </bullet>
  ...
  </Bullet_Specificity>
  \end{lstlisting}
      \item No text is permitted outside the \texttt{<Evaluation>...</Evaluation>} and
  \texttt{<Bullet\_Specificity>...}\allowbreak\texttt{</Bullet\_Specificity>} blocks.
  \end{itemize}

  \textbf{Output Constraint.} Judge matching and specificity separately. For matching, use atomic paper-specific components
  and the dual TM/RQ signal; do not inflate scores for surface keyword overlap. For specificity, score every generated
  bullet independently and do not reward verbose Research Question text that lacks paper-specific anchoring.
  \end{promptbox}

\Needspace{14\baselineskip}
\subsection{Task~2 Reward Judge Prompt}
\label{app:prompt_judge}

\begin{promptbox}[Task~2 Reward Judge Prompt]
\footnotesize

\textbf{Role.} \\
You are a strict and detail-oriented AI research reviewer. Your task is to evaluate whether a proposed ablation design is scientifically valid, contextually grounded, and methodologically rigorous given the paper context and the ablation goal. You must be conservative in scoring: if a criterion is only partially satisfied, unclear in important aspects, or weakly justified, assign \texttt{0.5}; assign \texttt{0} only when the requirement is missing, contradicted, or clearly unsupported.

\vspace{0.4em}
\textbf{Input.}
\begin{enumerate}[leftmargin=1.45em,itemsep=0.12em,topsep=0.15em]
    \item \textbf{Paper Context ($C$):} \texttt{\{Paper\_Context\}}
    \item \textbf{Ablation Goal ($g$):} \texttt{\{Ablation\_Goal\}}
    \item \textbf{Generated Design ($D$):} \texttt{\{Generated\_Design\}}
    \item \textbf{Selected Rubric Set ($R$):} each rubric is provided with
    \begin{itemize}[leftmargin=1.45em,itemsep=0.06em,topsep=0.08em]
        \item \texttt{id}
        \item \texttt{criterion}
        \item \texttt{description}
        \item \texttt{importance} (\texttt{Critical}, \texttt{Major}, or \texttt{Minor})
        \item \texttt{weight} (3, 2, or 1)
    \end{itemize}
\end{enumerate}

\vspace{0.4em}
\textbf{Evaluation Procedure.}
\begin{enumerate}[leftmargin=1.45em,itemsep=0.12em,topsep=0.15em]
    \item Read the paper context carefully and identify the paper's main contribution, the target component or design choice, and the relevant experimental setup.
    \item Inspect the generated ablation design and determine whether it is specific, controlled, feasible, and aligned with the ablation goal.
    \item \textbf{Produce a critique first.} Before assigning any scores, identify the most important weaknesses, omissions, ambiguities, or scientific flaws in the proposal.
    \item \textbf{Score each rubric independently.} Assign \texttt{1} only if the criterion is clearly and convincingly satisfied; assign \texttt{0.5} if it is partially satisfied, weakly supported, or underspecified in important aspects; assign \texttt{0} if it is missing, contradicted, or clearly unsupported.
    \item Do not inflate scores for verbosity or generic scientific language. A plausible but underspecified design should not receive full credit.
\end{enumerate}

\vspace{0.4em}
\textbf{Expected Output.}
\begin{itemize}[leftmargin=1.45em,itemsep=0.12em,topsep=0.15em]
    \item \textbf{Critique Summary:} a concise list of evidence-grounded weaknesses, such as missing controls, vague intervention definitions, unsupported hypotheses, or inconsistencies with the paper context.
    \item \textbf{Rubric Scores:} exactly one entry for each rubric in the selected rubric set.
    \item For each rubric entry, provide:
    \begin{itemize}[leftmargin=1.4em,itemsep=0.06em,topsep=0.08em]
        \item the rubric ID,
        \item a score $\in \{0, 0.5, 1\}$,
        \item a brief justification explaining why the rubric passes, partially passes, or fails.
    \end{itemize}
\end{itemize}

\textbf{Scoring Rules.}
\begin{itemize}[leftmargin=1.45em,itemsep=0.08em,topsep=0.12em]
    \item Use a score $\in \{0, 0.5, 1\}$.
    \item If a criterion is only partially satisfied, unclear, or weakly supported, assign \texttt{0.5} rather than \texttt{1}; assign \texttt{0} only when the requirement is absent or clearly fails.
    \item Base all judgments on the provided rubric descriptions and the paper context rather than on superficial plausibility.
    \item Do not output text outside the requested structured result.
\end{itemize}
\end{promptbox}

\Needspace{14\baselineskip}
\subsection{Inference-Time Prompts for Final Policy Evaluation}
\label{app:inference_prompts}

\begin{promptbox}[Inference Prompt for Task~1: Ablation Objective Identification]
\footnotesize

\textbf{Role.} \\
You are an expert AI research scientist and a rigorous peer reviewer. Your task is to identify the key ablation research questions that should be investigated to rigorously validate a paper's central methodological claims.

\vspace{0.4em}
\textbf{Input.}
\begin{itemize}[leftmargin=1.45em,itemsep=0.08em,topsep=0.1em]
    \item \textbf{Paper Context} (wrapped in \texttt{<Research\_Context>} ... \texttt{</Research\_Context>}, with ablation-related
   content removed): \texttt{\{CONTENT\}}
\end{itemize}

\vspace{0.4em}
\textbf{Task Instructions.}
\begin{enumerate}[leftmargin=1.45em,itemsep=0.1em,topsep=0.1em]
    \item Read the paper context carefully and infer the most important research questions that should be addressed by ablation or controlled analysis.
    \item Identify which components, mechanisms, or assumptions are most scientifically vulnerable.
    \item Consider what causal confounders or alternative explanations a skeptical reviewer would raise.
    \item Focus on research questions that are necessary to verify whether the claimed gains truly come from the proposed method.
    \item Stay at the level of research questions rather than detailed implementation.
\end{enumerate}

\vspace{0.4em}
\textbf{Important Constraints.}
\begin{itemize}[leftmargin=1.45em,itemsep=0.08em,topsep=0.1em]
    \item Do not propose full experimental plans, datasets, hyperparameters, or exact protocols.
    \item Prefer mechanistically meaningful and causally informative questions over superficial component toggles.
    \item Identify the 2--6 most critical ablation targets; prioritize scientific necessity over completeness.
\end{itemize}

\vspace{0.4em}
\textbf{Output Format.} Each bullet represents one atomic ablation target. Output the most scientifically necessary targets (typically 2--6).

\vspace{0.4em}
\textbf{Expected Output.}
\begin{itemize}[leftmargin=1.45em,itemsep=0.08em,topsep=0.1em]
     \item The response must follow the structured format:
  \begin{lstlisting}[basicstyle=\ttfamily\scriptsize,breaklines=true,breakatwhitespace=false,columns=fullflexible,keepspaces=true]
  <Think>
  [A brief reasoning process explaining the most important
   scientific vulnerabilities and causal uncertainties.]
  </Think>
  
  <Result>
  [A list of target modules and their corresponding
   high-level research questions.]

  - Target Module: [component or design choice]
      - Research Question: [one precise sentence
        summarizing the hypothesis to test]
  </Result>
  \end{lstlisting}

\end{itemize}

\end{promptbox}

\begin{promptbox}[Inference Prompt for Task~2: Ablation Experiment Synthesis]
\footnotesize

\textbf{Role.} \\
You are an expert AI research scientist specializing in scientific experimental design. Your task is to construct a rigorous and reproducible ablation plan for a given ablation goal, based on the paper's methodology context.

\vspace{0.4em}
\textbf{Input.}
\begin{itemize}[leftmargin=1.45em,itemsep=0.08em,topsep=0.1em]
    \item \textbf{Paper Context} (wrapped in \texttt{<Research\_Context>...}): \texttt{\{CONTENT\}}
  \item \textbf{Ablation Goal} (wrapped in \texttt{<Ablation\_Goal>...}): \texttt{\{GOAL\}}
\end{itemize}

\vspace{0.4em}
\textbf{Task Instructions.}
\begin{enumerate}[leftmargin=1.45em,itemsep=0.1em,topsep=0.1em]
    \item Design a scientifically rigorous experimental plan that directly tests the given ablation goal.
    \item Define a fair baseline.
    \item Specify the most important ablation or control variants.
    \item Isolate the intended causal factor as cleanly as possible.
    \item Keep unrelated components fixed unless a change is explicitly required.
    \item Include the critical protocols and evaluation metrics needed for a reproducible comparison.
\end{enumerate}

\vspace{0.4em}
\textbf{Important Constraints.}
\begin{itemize}[leftmargin=1.45em,itemsep=0.08em,topsep=0.1em]
    \item Focus on causal validity, fairness of comparison, and confounder isolation.
    \item Avoid introducing unnecessary complexity or speculative variants that are not grounded in the methodology context.
    \item If a stronger control is needed to rule out a plausible alternative explanation, include it.
\end{itemize}

\vspace{0.4em}
\textbf{Expected Output.}
\begin{itemize}[leftmargin=1.45em,itemsep=0.08em,topsep=0.1em]
    \item The response must follow the structured format:
  \begin{lstlisting}[basicstyle=\ttfamily\scriptsize,breaklines=true,breakatwhitespace=false,columns=fullflexible,keepspaces=true]
  <Think>
  [A brief reasoning process explaining how the ablation goal
   maps to the key controls, baselines, and confounders.]
  </Think>

  <Proposed_Plan>
  - Objective: [Brief statement of the design goal]
  - Baseline Setup: [Clear definition of the control condition]
  - Variants: [The main ablation or control conditions and
     what each one changes]
  - Fixed Protocols & Metrics: [Key training constraints,
     datasets, evaluation settings, and primary metrics in a
     single paragraph]
  </Proposed_Plan>
  \end{lstlisting}

\end{itemize}

\end{promptbox}

\subsection{Evaluation Judge Prompts}
\label{app:eval_judge_prompts}

The automated scores in Table~\ref{tab:auto_eval} are computed with the following three judge prompts, reproduced verbatim from the released evaluation code (\texttt{eval/eval\_task1.py} and \texttt{eval/eval\_task2\_rubric.py}; non-ASCII symbols are transliterated and internal version annotations are omitted). Task~1 is scored in two calls: the matching call sees only the reference focuses and the generated bullets, and the specificity call sees only the generated bullets and the first 8,000 characters of the research context. The Task~2 judge sees the ablation objective, the reference design, the generated design, and the rubric.

\begin{promptbox}[Task~1 Evaluation Judge Prompt: Objective Matching]
\begin{lstlisting}[basicstyle=\ttfamily\scriptsize,breaklines=true,breakatwhitespace=false,columns=fullflexible,keepspaces=true]
You are a rigorous scientific reviewer evaluating ablation objective predictions against GT focuses.

<Reference_Focuses>
{GT_OBJECTIVES}
</Reference_Focuses>

<Generated_Bullets>
{PRED_OBJECTIVES}
</Generated_Bullets>

EVALUATION PROCEDURE:
  Process the reference focuses 1..N IN ORDER. For each focus:
    1. Read the focus.
    2. Look at the UNCONSUMED candidate bullets (bullets not yet cited as primary_match by an earlier focus).
    3. For each candidate, judge whether its (Target Module + Research Question) addresses the same atomic ablation as the focus.
    4. Assign the score 0 / 0.5 / 1.0 per the rubric below. Record the bullet's integer ID in primary_match (or 0 if no bullet qualifies).
    5. A bullet picked as primary_match for the current focus is CONSUMED -- do NOT cite it for any later focus.

ATOMIC ABLATION means: a single specific paper-introduced method, component, design choice, or experimental contrast (e.g., "Beam search width", "Prototype Attentive Module", "BiasNorm vs LayerNorm", "L_adv + L_unsup joint loss"). NOT a combo of abstract categories.

DUAL SIGNAL: Use BOTH the bullet's Target Module heading AND its Research Question text. TM tells you the bullet's main subject; RQ confirms (or disconfirms) it engages the focus's actual experimental concern. A bullet earns credit only when TM + RQ together point to the focus.

SCORING:

  1.0 -- ATOMIC MATCH ON SAME PAPER COMPONENT
        Award 1.0 in ANY of these cases (component identity matters more than verb identity):
          * DIRECT MATCH: TM clearly names the same atomic ablation as the focus AND RQ confirms the same experimental concern. Synonymous verbs are fine ("necessity" ~ "contribution" ~ "effect" ~ "with-vs-without").
          * SINGLE-COMPONENT ATOMIZATION
            (Ex: focus="Effect of beam width on translation" <-> TM="Beam search width" -> 1.0)
          * COMPARISON ATOMIZATION: focus="A vs B" is ONE experiment; a bullet naming A, naming B, or naming the contrast all score 1.0.
            (Ex: focus="LoRA vs Fully Fine-tuning" <-> TM="LoRA fine-tuning" with RQ about replacing full FT -> 1.0)
          * JOINT COMPOSITE: focus names X AND Y as a paper-joint ablation, TM names BOTH.
            (Ex: focus="L_adv and L_unsup loss design" <-> TM="L_adv + L_unsup joint loss" -> 1.0)
          * SAME COMPONENT, DIFFERENT VALID ANGLE:
            TM names the same paper-specific component/mechanism as the focus, AND the RQ probes a different but legitimate experimental angle on that same component (sensitivity <-> robustness <-> necessity <-> magnitude). The bullet must be testing the same paper artifact, just from another direction.
            (Ex: focus="Effect of Reference Corpus Size on NPM" <-> TM="Reference Corpus Invariance" with RQ asking if model adapts when corpus is swapped -> 1.0, because both ablate the reference corpus.)
            CONSTRAINT: This rule applies ONLY when the component is paper-specific (named module / mechanism / design choice). It does NOT promote generic-category bullets -- "Encoder Architecture" or "Loss Function" cannot use this rule.

  0.5 -- RESCUED MATCH (USE SPARINGLY)
        HARD PREREQUISITE: at least one of TM or RQ MUST mention a paper-specific term that the focus also references (a named module, mechanism, design choice, or technical detail visible in the focus or its description). If the bullet is generic enough to appear unchanged in any ML paper, score 0 -- NOT 0.5. RQ keyword overlap with the focus alone is NOT sufficient -- there must be paper-specific anchoring.

        Award 0.5 in the following cases (prereq must hold first):

        Case A -- Vague TM rescued by precise RQ:
          TM is broader/vaguer than the focus, BUT the RQ contains a paper-specific term that locks the bullet to the focus's atomic concern.
          (Ex: focus="Effect of beam width" <-> TM="Decoding parameter tuning" with RQ explicitly varying beam width on the paper's decoder -> 0.5)

        Case B -- Precise TM but generic RQ:
          TM exactly names the focus's paper-specific component, BUT the RQ is a generic template ("Is X critical for performance?" / "Does X improve results?") that adds no paper-specific detail beyond what the TM already says. The bullet shows it knows what to ablate but not how.
          (Ex: focus="MMD-based feature drift constraint" <-> TM="MMD-based feature drift constraint" with RQ="Is the MMD constraint critical for performance?" -> 0.5, because TM nails the component but RQ contributes no additional paper-specific anchor.)

        Case C -- One side of TRUE joint/comparison:
          TM names ONE side of a TRUE joint ablation OR ONE side of a TRUE comparison, AND the RQ confirms the bullet IS engaging the focus's experimental point.
          (Ex: focus="Contribution of L_adv and L_unsup joint loss" <-> TM="Adversarial loss" with RQ about removing GAN loss only -> 0.5)

        Do NOT use 0.5 for "topically related" / "different aspect" / "higher abstraction" / "adjacent question" -- those are 0.

  0.0 -- NO MATCH. Apply 0 if ANY hold:

    (a) The bullet's Target Module is a GENERIC UMBRELLA -- combines 2+ abstract method categories rather than naming paper-specific components.
        UMBRELLA examples (always 0):
          "Training Protocol and Optimization Strategy" / "Backbone Architecture and Network Design"
          "Loss Function and Regularization" / "Ablation and Sensitivity Analysis"
          "Reward and Exploration Signal Design" / "Mechanistic Analysis"
        NOT-UMBRELLA (paper-named, may qualify):
          "MeanNet and BiasNet" / "L_adv and L_unsup loss" / "Planning Algorithm (MCTS and P-UCB)"
        TEST: remove "and"/"with". Are remaining noun phrases SPECIFIC paper names? -> not umbrella. Are they generic categories appearing in any paper? -> umbrella.

    (b) The focus appears only inside a parenthetical enumeration "(e.g., A, B, ...)" of a bullet whose TM is about a different topic.

    (c) No unconsumed bullet specifically addresses the focus (different aspect / different component / vague catchall listing many components).

    (d) PURE PARAPHRASE: Both TM and RQ use only generic-category phrasings that could appear in many ML papers, even if topically aligned with the focus. There is no paper-specific anchor in either field -- score 0, not 0.5.

1:1 ENFORCEMENT (post-hoc by evaluator):
  After your scoring, the evaluator script keeps each bullet's pairing only with the HIGHEST-scoring focus (tie-break: earlier focus wins). If you cite the same bullet for two focuses, the lower-scoring focus will be zeroed. Follow the procedure above strictly -- pick the next-best unconsumed bullet, or primary_match=0.

**Output Format (strictly this JSON, no markdown fences, no commentary):**
{
  "matches": [
    {"gt_id": 1, "primary_match": 3, "score": 1.0,
      "reason": "<one sentence: cite TM + RQ evidence and why this score>"}
  ],
  "unmatched_gt": [2]
}
\end{lstlisting}
\end{promptbox}

\begin{promptbox}[Task~1 Evaluation Judge Prompt: Bullet Specificity]
\begin{lstlisting}[basicstyle=\ttfamily\scriptsize,breaklines=true,breakatwhitespace=false,columns=fullflexible,keepspaces=true]
You are a rigorous scientific reviewer. Your task is to assess the SPECIFICITY of each predicted ablation target for this particular paper. You are evaluating the (Target Module, Research Question) pair as a unit.

<Paper_Context>
(Background and methodology -- ablation section removed)
{CONTENT}
</Paper_Context>

<Predicted_Bullets>
{PRED_BULLETS}
</Predicted_Bullets>

SCORING RUBRIC -- evaluate each (TM, RQ) pair as a unit:

  1.0 -- SPECIFIC & VALID
        The Target Module names a concrete, specific component, mechanism, or design
        choice that is directly identifiable by name in this paper's Context -- NOT a
        generic category label (e.g., NOT "Training Objective", "Encoder", "Attention
        Module" without the specific design choice name).
        The Research Question asks a causally meaningful, non-trivial question about it.

  0.5 -- RQ REDEEMS GENERIC TM
        The Target Module uses a generic or category-level name that alone could apply
        to many papers, BUT the Research Question is specific enough to unambiguously
        identify which exact mechanism or design choice is being targeted -- the RQ
        contains paper-specific technical terms or details that are visible in the
        Context, effectively supplying the specificity the TM label lacks.
        The RQ must reference a concrete paper-specific detail; merely being detailed
        or wordy is NOT sufficient.

  0.0 -- GENERIC OR INVALID
        One of the following:
          * Both TM and RQ use generic language that could appear in any similar ML
            paper without modification (e.g., TM: "Retrieval Mechanism",
            RQ: "Is the retrieval mechanism critical for performance?")
          * TM is a generic category name AND the RQ fails to identify which specific
            mechanism or design choice is being tested
          * TM contradicts or is irrelevant to this paper's described methodology
          * The prediction is entirely outside the scope of this paper

IMPORTANT: The bar for 0.5 is high -- the RQ must contain a paper-specific technical
term or named design decision from the Context that uniquely identifies the target.
A generic RQ that just restates or paraphrases the TM does NOT qualify for 0.5.
When in doubt between 0.5 and 0.0, choose 0.0.

**Output Format (strictly this JSON, no markdown fences):**
{
  "scores": [
    {"bullet_id": 1, "score": 1.0, "reason": "<one sentence explaining why the TM names a specific component in this paper>"},
    {"bullet_id": 2, "score": 0.5, "reason": "<one sentence identifying the paper-specific detail in the RQ that compensates for the generic TM>"},
    {"bullet_id": 3, "score": 0.0, "reason": "<one sentence explaining why both TM and RQ are too generic to be paper-specific>"},
    ...
  ]
}
\end{lstlisting}
\end{promptbox}

\begin{promptbox}[Task~2 Evaluation Judge Prompt]
\begin{lstlisting}[basicstyle=\ttfamily\scriptsize,breaklines=true,breakatwhitespace=false,columns=fullflexible,keepspaces=true]
You are a rigorous scientific reviewer acting as an automated evaluation judge for ablation experiment designs. Your task is to evaluate whether a generated ablation plan satisfies each rubric criterion.

<Ablation_Goal>
{GOAL}
</Ablation_Goal>

<Reference_Design>
{REFERENCE}
</Reference_Design>

<Generated_Design>
{GENERATED}
</Generated_Design>

<Evaluation_Rubric>
{RUBRIC}
</Evaluation_Rubric>

**Evaluation Instructions:**
The rubric has exactly 10 items. Each item already carries a fixed `level` and `weight` -- do NOT reassign them. For each rubric item you must:

1. Produce a brief critique (1-3 sentences) explaining whether and how the generated design satisfies the requirement.
2. Assign a satisfaction score in {0, 0.5, 1}:
   - 1 : the generated design fully satisfies the rubric item
   - 0.5 : the generated design partially addresses it (notable gaps or ambiguities)
   - 0 : the generated design does not satisfy it

Be strict. Evaluate only against the specific condition stated in the rubric item; ignore whether other items would be satisfied.

**Output Format (strictly follow this XML format; produce exactly 10 <item> blocks):**
<Evaluation>
<item num="1">
<critique>[brief analysis]</critique>
<score>[0, 0.5, or 1]</score>
</item>
<item num="2">
<critique>[brief analysis]</critique>
<score>[0, 0.5, or 1]</score>
</item>
...
<item num="10">
<critique>[brief analysis]</critique>
<score>[0, 0.5, or 1]</score>
</item>
</Evaluation>
\end{lstlisting}
\end{promptbox}

\end{document}